\documentclass[12pt]{article}
\usepackage{setspace}
\usepackage[T1]{fontenc}
\usepackage{lmodern}
\usepackage{iftex}
\RequireXeTeX
\usepackage{fontspec}
\newfontfamily\zhfont{NotoSerifCJKsc-Regular.otf}[Path=fonts/, Scale=0.92]
\newcommand{\zh}[1]{{\zhfont\XeTeXlinebreaklocale "zh"\XeTeXlinebreakskip=0pt plus 1pt\relax #1}}
\newcommand{\term}[2]{\emph{#1}~\zh{#2}}
\usepackage[a4paper,margin=1in]{geometry}
\usepackage{graphicx}
\usepackage{booktabs}
\usepackage{array}
\usepackage{amsmath}
\usepackage{amssymb}
\usepackage{microtype}
\DeclareMicrotypeSet[protrusion]{latinonly}{encoding=T1}
\UseMicrotypeSet[protrusion]{latinonly}
\usepackage[font=small,labelfont=bf]{caption}
\usepackage{enumitem}
\usepackage[round,authoryear]{natbib}

\usepackage{placeins}
\usepackage[hidelinks]{hyperref}
\usepackage{subcaption}
\usepackage[title]{appendix}
\usepackage{tikz}
\usetikzlibrary{arrows.meta,positioning,fit,backgrounds,calc}

\definecolor{accent}{RGB}{31,94,91}
\definecolor{accent2}{RGB}{154,74,50}
\definecolor{figgray}{RGB}{130,130,126}
\definecolor{hair}{RGB}{214,214,208}
\tikzset{
  figfont/.style={font=\footnotesize, >={Stealth[length=4.2pt,width=3.4pt]}},
  flow/.style={->, draw=black!75, line width=.6pt, rounded corners=3pt},
  stagestep/.style={draw=accent, fill=accent!7, line width=.7pt, rounded corners=3pt,
    minimum height=.95cm, text width=1.95cm, align=center, inner sep=3pt,
    font=\footnotesize\bfseries},
  reader/.style={draw=accent, fill=white, line width=.7pt, rounded corners=3pt,
    minimum height=.5cm, text width=2.3cm, align=center, inner sep=2pt,
    font=\scriptsize},
  badge/.style={circle, fill=accent, text=white, font=\scriptsize\bfseries,
    inner sep=0pt, minimum size=11pt},
  grp/.style={draw=black!30, fill=black!3, rounded corners=5pt, inner sep=7pt},
  lbl/.style={font=\scriptsize, align=center, text=black!70, inner sep=1pt},
  outl/.style={font=\scriptsize, align=left, inner sep=1pt},
  feedback/.style={->, draw=accent2, line width=.7pt, dashed,
    dash pattern=on 3pt off 2pt, rounded corners=4pt},
  hzfont/.style={font=\scriptsize, >={Stealth[length=4pt,width=3.6pt]}},
  pageframe/.style={draw=hair, line width=.4pt},
  band/.style={draw=accent, line width=.8pt, fill=accent, fill opacity=.05,
    rounded corners=1.2pt},
  bandblank/.style={draw=accent, line width=.8pt, dashed,
    dash pattern=on 2.5pt off 1.8pt, rounded corners=1.2pt},
  vorder/.style={->, draw=accent, line width=.8pt},
  vleader/.style={draw=accent, line width=.5pt, dash pattern=on .8pt off 1.2pt},
  vname/.style={draw=accent, line width=.8pt, fill=accent, fill opacity=.10,
    text opacity=1, rounded corners=.8pt},
  vann/.style={draw=figgray!70, line width=.45pt, rounded corners=.8pt},
  vhead/.style={draw=accent2, line width=.7pt, rounded corners=.8pt},
  vcont/.style={draw=figgray, line width=1pt, rounded corners=.8pt},
  vlink/.style={draw=accent2, line width=.5pt},
  panellbl/.style={font=\footnotesize\bfseries, inner sep=0pt},
  bandno/.style={circle, fill=accent, text=white, font=\scriptsize\bfseries,
    inner sep=0pt, minimum size=10pt},
  bandnoblank/.style={bandno, fill=white, draw=accent, text=accent,
    line width=.6pt},
  crosscol/.style={draw=accent2, line width=1pt, rounded corners=1pt},
}

\graphicspath{{figures/}}
\title{An Automated Pipeline for Building Family Trees from Scanned Chinese Genealogies\thanks{This project benefited from discussions with Pan Chen, Peiyuan Li, Bob Lin, Joe Price, Hsiang-An Wang, Melanie Xue, Hongzhong Yan, Sen Yan, and audiences at the Warwick CAGE Summer School, SHUFE, and the LSE Workshop on Genealogical Sources in Economic History. Excellent research assistance was provided by Gelin Huang, Harry Peng, Liaoyuan Zhang, and Jing Zhao. The authors acknowledge support from HKUST, as well as National Institutes of Health NICHD grant HD 042731-01 (Shiue). Contact: yyubv@connect.ust.hk, carol.shiue@gmail.com, wolfgangk@ust.hk.}}
\author{
  Yue Yu \\
  HKUST
  \and
  Carol H. Shiue \\
  HKUST, U Colorado, CEPR, NBER
  \and
  Wolfgang Keller \\
  HKUST, U Colorado, CEPR, NBER
}

\date{\today}

\begin{document}
\maketitle
\vspace{-3.0em}

\begin{abstract}
\noindent Chinese genealogies are among the longest continuous records of families available for any historical population. Although tens of thousands of these books survive, many covering fifteen or twenty generations, only a small fraction have been used in quantitative research. The challenge is not simply one of transcription. Genealogies typically express kinship relationships between individuals spatially in page layouts, and biographical entries of close relatives may extend across pages, sometimes in different sections of the volume, requiring individuals to be identified from references scattered throughout the book. We develop an automated end-to-end pipeline that addresses these problems by combining layout-specific reading with the extraction of structured records, and finally the reconstruction of intergenerational links. Applied to a random sample of 120 genealogies, our pipeline recovers information on more than 250,000 men. Comparison with a manually transcribed genealogy shows agreement on 97 percent of father--son links, including differences arising from adoption conventions. Additional checks using information within each book and comparisons with historical demographic evidence provide further evidence of reliability. Beyond Chinese genealogies, the approach offers a framework for recovering structured and relational information from sources in which the organization of the original documents carries information that ordinary transcription cannot preserve.

\end{abstract}

\newpage
\section{Introduction}
\label{sec:background}

\label{sec:source}

Chinese lineage genealogies (\term{zupu}{族譜}) provide an unusually rich source of historical information on individuals and their descendants over successive generations \citep{szonyi2002, wang2023genealogy}. Compiled by patrilineal descent groups to record their members and descent from a common ancestor, many lineages extend over fifteen or twenty generations. The books contain information on birth and death dates, marriage, education, official positions, social standing, and burial places. Tens of thousands of genealogies survive, covering a broad swath of society, and Chinese genealogies are among the longest continuous population records available for any society. At the heart of the book is the genealogical record (\term{shixi}{世系}), which shows how each male member is descended from the founding ancestor. The possibility of tracing individuals and their descendants over several centuries makes these records particularly valuable for studying the role of family and norms for long-run economic processes as well as fertility, human capital accumulation, and social mobility \citep{liu1978, telford1986, harrell1987,shiue2016,shiue2025,xue2026}. 

Chinese genealogies also have the advantage that father--son relationships are recorded within a single compiled volume. In contrast to population or census registers, where linkages require matching individuals across separate registers and successful matching depends on name commonality, literacy, and wealth, Chinese genealogies record father--son relationships directly. In addition, membership in the descent group is determined by kinship and ancestry, where all male agnates are members of the descent group, regardless of occupation, wealth, or literacy. The core principles of genealogical compilation thus give Chinese genealogies the potential to document families across a wide range of social and economic circumstances.

Despite their advantages, relatively few genealogies have been incorporated into quantitative research due to their scale and complex organization. The obstacle is not simply that the records are difficult to read. The main challenge in processing Chinese genealogies is that the intergenerational structure of the lineage and the personal details of each member must be recovered from typographic positions, prose conventions, and references distributed across the book. The same relationship may be represented in more than one way. Pedigree charts show descent through names placed in generational layers and connected by lines, whereas biographical registers give each man a prose entry, often in unpunctuated classical Chinese. A single man may appear in his father’s list of sons, in his own entry, and in the entries of his descendants, with these references separated by many pages. Moreover, similar given names can make it difficult to distinguish different men from each other without additional information, while some men may be referred to by different forms of their names. Thus, even an accurate transcription of all the characters in a book would not, by itself, yield a family tree because visual cues in the page layout must be used to interpret the reading order of the characters, and references scattered across many pages must be linked to the correct individuals. Experienced human genealogists can do this, but manual reconstruction imposes limits on scope and replicability.



\paragraph{Our approach}
To address these issues, we present an automated method that can be used to recover the individual's biographical details, as well as the linked family relationships that are contained in Chinese historical genealogies.\footnote{An interactive demonstration of the pipeline is at \url{https://chinese-genealogies.github.io/}.} Reconstructing complete family trees from scanned pages requires solving three problems: descent relationships are encoded visually in page layouts, individual attributes are written in unpunctuated classical Chinese prose that crosses page breaks, and references to the same person are scattered across the book among many namesakes.
We describe the process as a three-stage pipeline in the following. 

In the first stage, we recover the information conveyed by the layout in each page by converting page images into an ``annotated transcription'' that preserves layout structure alongside the recognized text. Because genealogies use three distinct page designs---vertical columns, horizontal bands, and pedigree charts---we first classify each page's layout, run optical character recognition (OCR) to obtain the position and size of every character, and apply a layout-specific reader to reconstruct the reading order and record the relational cues carried by the page's visual structure and spatial organization.

In the second stage, we move from page transcriptions to structured records. Using a vision--language model and a large language model (LLM) in two passes, we first correct OCR and ordering errors against the page image and then parse the classical Chinese prose into person and essay records, processing consecutive pages with carried-over context so that entries split across a page break are coherently joined.

In the third stage, we advance from page-level records to linking these records into a family tree. This stage resolves multiple records into distinct individuals, recovers father--son links, and assigns generations. Because names frequently repeat within a lineage and a single wrong link or misread generation shifts every descendant below it, we combine local rule-based record linkage---which scores candidate fathers on corroborating kin, dates, and character visual similarity---with a global check that repairs the tree and assigns generations jointly across the book.

\paragraph{Validation and comparison with hand-curated data} We apply the pipeline to 120 genealogies drawn at random from the collections of the Shanghai Library and FamilySearch, of which 114 contain genealogical records, yielding 256,546 men. We evaluate the output in three complementary ways. First, in a comparison with an independent manual transcription of the Ma lineage of Tongcheng (Section~\ref{sec:handcoded}),\footnote{The manual transcription was compiled by more than ten researchers at Shanghai University of Finance and Economics; the Ma lineage of Tongcheng has been studied previously \citep{telford1990,shiue2025}.} the pipeline recovers 95\,\% of transcribed men (admitting variant characters) and agrees with human extraction on 97\,\% of father--son links and 97--98\,\% of birth and death years (within one year). Second, to assess quality across all 114 books without manual labels, we run an automated screen combining end-to-end consistency checks and structural diagnostics to flag defects and grade each book's usability (Section~\ref{sec:labelfree}); in the median book, 89\,\% of stated parentage headings are realized as links, only 3.8\,\% disagree with the stated father, and no links reverse father--son birth order. Third, across 1500--1799 birth cohorts, estimated adult male life expectancy tracks hand-compiled life tables for 49 Ming--Qing lineages \citep{liu1992,zhao1997} within an average absolute relative difference of roughly 4\,\%, reproducing both the level and long-run trajectory of adult survival in historical genealogies (Section~\ref{sec:history}).

\paragraph{Related literature and contributions} First, we build on recent research employing Chinese family genealogies. Existing research has employed genealogies of about 40,000 people from Tongcheng (Anhui) to study fertility, human capital, and social mobility \citep{shiue2017, shiue2025} and roughly the same number from the lower Yangtze to study marriage, child survival and reproduction \citep{hu2023}.\footnote{See also \citet{dai2025} for 20th century China.} Larger samples are possible by relying on information provided by genealogy websites (e.g. FamilySearch) and augmented by crowd-sourcing \citep{xue2026}. These approaches, however, rely on human transcription and linking, which is labor- and skill-intensive. Our pipeline automates these tasks while achieving results comparable to manual transcription. The present work processes roughly ten times as many genealogies as were used in the studies of \citet{shiue2017} and \citet{hu2023} combined, and it is scalable. Moreover, because it is rules-based, our automated approach enhances transparency and replicability; unstated decisions regarding data cleaning and sample construction can materially affect the results \citep{huntingtonklein2021influence}. 

Second, this paper belongs to the literature on large-scale family reconstitution and record linkage, including research based on Quebec parish acts and civil registers (PRDH and BALSAC; \citealt{dillon2018,vezinabournival2020}).\footnote{PRDH stands for the \emph{Programme de recherche en d\'emographie historique} at the Universit\'e de Montr\'eal, and BALSAC is the Quebec population database at the Universit\'e du Qu\'ebec \`a Chicoutimi. For the Netherlands, see LINKS (LINKing System for historical family reconstruction; \citealt{mandemakers2023}).} Increasingly, such projects rely on computer assistance---for instance, \citet{milani2011} reconstruct multi-generational pedigrees in Italian founder populations from civil and parish registers, and \citet{price2021} use crowd-created family trees to train machine-learning models for full-count census linking. 

The present paper also contributes to the broader literature on automated historical record linkage \citep{abramitzky2021}. In this literature, family trees are commonly assembled from separate parish, civil-registration, census, and vital-event records, each of which records one event with its participants. Linking these cross-sectional records across generations yields results that vary, for example, with name commonality, wealth, literacy, and birth cohort. Chinese genealogies resolve a key issue inherent in name matching in European and North American documents in that intergenerational relationships are recorded directly. Moreover, sons of all lineage members belong to the lineage regardless of their social standing. While actual inclusion and the completeness of demographic information in practice may still vary with status, lineage membership is defined by ancestry rather than wealth, thereby reducing an important source of socioeconomic selection. 

While most family-reconstitution approaches begin with records reduced to the fields of a predefined schema, some authors have recently extended the task to include processing of scanned images \citep{tarride2023}. Other work has expanded the approach to construct intergenerational trees after extracting events from  semi-structured histories \citep{embley2021}.\footnote{The former add page classification, handwriting recognition, named-entity extraction and act identification to produce records intended for BALSAC linkage, while the latter consider events from three books of semi-structured English-language histories to generate intergenerational links for about 30,000 records.} In both cases, however, the information used to establish kinship relationships is represented as linear text, with kinship roles expressed in language. Because a Chinese genealogy may instead encode a relationship through character size, position or a drawn line, and may separate a reference to a father or son from that person's entry by many pages, methods built on linear text do not readily transfer. We therefore preserve layout information by passing an annotated transcription between the stages of our pipeline. Moreover, standard linkage methods are insufficient, because in a logographic script, recognition errors often involve substitutions between visually similar characters, which phonetic and string matching methods cannot adequately capture \citep{yu2026}. By addressing both challenges, we advance this literature and show how to extract and link records when relational information is encoded in non-linear page layouts and logographic script rather than plain alphabetic text.

Third, the present paper contributes to the literature on historical document extraction and validation. Progress has been made on Chinese genealogies to automate parts of the process.  A bootstrapped sequence model can extract persons and relations from a linearized model \citep{baoren2022}; we know how to integrate heterogeneous genealogy data collected from online sources \citep{wu2021}, and how to classify bordered and borderless genealogy layouts while localizing their components \citep{youwang2023}.\footnote{The ICDAR 2019 competition (hosted by FamilySearch) invited researchers to propose methods for recognizing Chinese characters and text lines in genealogy page images \citep{saini2019icdar}. More recent benchmarks have extended recognition to character, line, layout and reading-order recognition across complex books \citep{shi2023m5,shi2025}; these advances address important stages of document processing, but stop short of converting page images into personal structured data.} These methods provide components of an image-to-tree pipeline, but an end-to-end method that recovers complete records with their page evidence and resolves them across the book is still missing.

Completeness is not the only reason why an end-to-end method is preferred. Recent work in different settings has argued that document structure and validation should not be separated from the data extraction part as such. In particular, \citet{johansen2026} require machine-generated historical variables to be validated against hand-coded ground truth.\footnote{Along the same lines, \citet{blomqvist2023} combine purpose-built segmentation with handwriting recognition for a Swedish tax register and evaluate the segmentation rather than treating it as neutral pre-processing, and \citet{backerperal2025} use multimodal models to digitize heterogeneous tables and assess both agreement with hand-checked data and whether extraction errors change the downstream analysis.} This means that the relevant standard is not merely readable text, but a structured object whose errors can be measured and whose claims can be traced to the source.

Finally, one advantage of end-to-end automated processing over human entry by hand is that it allows us to preserve the mapping of coded data back to the genealogy. Whereas manual transcription typically does not provide the researcher with immediate access to the original pages once the data has been entered, our approach retains this connection, allowing subsequent researchers to return to the source directly when validating the extracted information. Book identity and the compiler's recorded text remain part of the resulting data, together with the prefaces and editorial principles that explain how the book was compiled and whom it sought to include \citep{wang2023genealogy}.

The remainder of this paper is as follows. Section~\ref{sec:problems} gives an overview of the key issues that need to be addressed. A step-by-step analysis of our substantive choices---the nuts and bolts---is presented in Section~\ref{sec:pipeline}. The following Section~\ref{sec:evaluation} is devoted to evaluation of the present approach, encompassing metrics internal to the genealogy itself as well as metrics that compare our automated extraction with human extraction. A concluding discussion is presented in Section~\ref{sec:discussion}. The appendices provide implementation details, prompt summaries, corpus statistics, and additional validation diagnostics.

\section{Measurement Problems in Chinese Genealogies}
\label{sec:problems}

Our goal is to recover from each scanned genealogy, in the terminology of graph theory, a directed forest of biological descent, augmented by adoptive father--child links
\[
  G = (V,\, B,\, A),
\]
in which each node $v \in V$ represents an individual recorded in the book.\footnote{Because Chinese genealogies trace descent patrilineally through sons, they generally do not follow the descendants of daughters \citep{dai2025}; a daughter given a standalone entry of her own is nevertheless retained as a node.} The edge sets $B$ and $A$ contain biological father- and adoptive father--child links, respectively, with $B \cap A = \varnothing$ and every node having in-degree at most one in each set (at most one biological father and at most one adoptive father). Each edge retains the textual or visual evidence on which it rests. Each node carries a record
\[
  r(v) = \bigl(\text{names}(v),\; \text{kin}(v),\; t(v),\; p(v)\bigr),
\]
where $\text{names}(v)$ are the individual's personal and courtesy names, $\text{kin}(v)$ the kinship statements in the entry (cited biological and adoptive fathers, listed sons, and stated generation), $t(v)$ the verbatim entry text from which birth and death years and other attributes are derived, and $p(v)$ the source pages. For biological father--child links, a generation labeling $g : V \to \mathbb{Z}$ satisfies
\[
  g(v) = g(u) + 1 \quad \text{for every } (u,v) \in B,
\]
whereas adoptive links impose no fixed generational offset. Alongside the tree, we retain the book's essays $\mathcal{E} = \{e_1, \dots, e_m\}$, which record the lineage's history and editorial rules.

Recovering $G$ and $\mathcal{E}$ from scanned pages requires three transformations: from page images to text in reading order, from ordered text to structured records, and from page-level records to a linked family tree. Each transformation confronts a measurement problem inherent to the source, which explains why existing methods cannot be applied directly to scanned \emph{zupu}. The subsections of this section discuss three challenges that motivate the design of our pipeline. First, the position of names and the lines connecting them convey family relationships, so recognizing characters alone is not enough to recover the information on a page (Section~\ref{sec:layout}). Second, biographical entries are written in unpunctuated classical Chinese prose that routinely crosses page breaks without explicit boundaries, making it difficult to determine where one person's record ends and another begins (Section~\ref{sec:prose}). Third, references to the same person are often scattered across different sections of the book, while multiple men may share the same name, making it difficult to identify individuals and reconstruct the family tree (Section~\ref{sec:kinship}).

\subsection{Page Layout Conveys Meaning}
\label{sec:layout}

Unlike ordinary text, the layout and typography of genealogy books carry critical information that cannot be recovered from the characters alone. An optical character recognition (OCR) service can detect characters on a page, but it will typically convert the text into a single string, losing their original reading order. This can mix text that serves different functions---a man's name, his relation to his father, or the text of his entry. Prior large-scale digitization has addressed such layout problems through what is called generic region detection. This approach succeeds as long as the source is assembled from a stable set of region types whose reading logic is uniform across the corpus.\footnote{See, e.g., \citet{dell2023american} who extract structured text from historical U.S. newspapers by detecting content regions---articles, headlines, bylines---and linking them using fixed rules.} 

\begin{figure}[t]
\centering
\includegraphics[width=\textwidth]{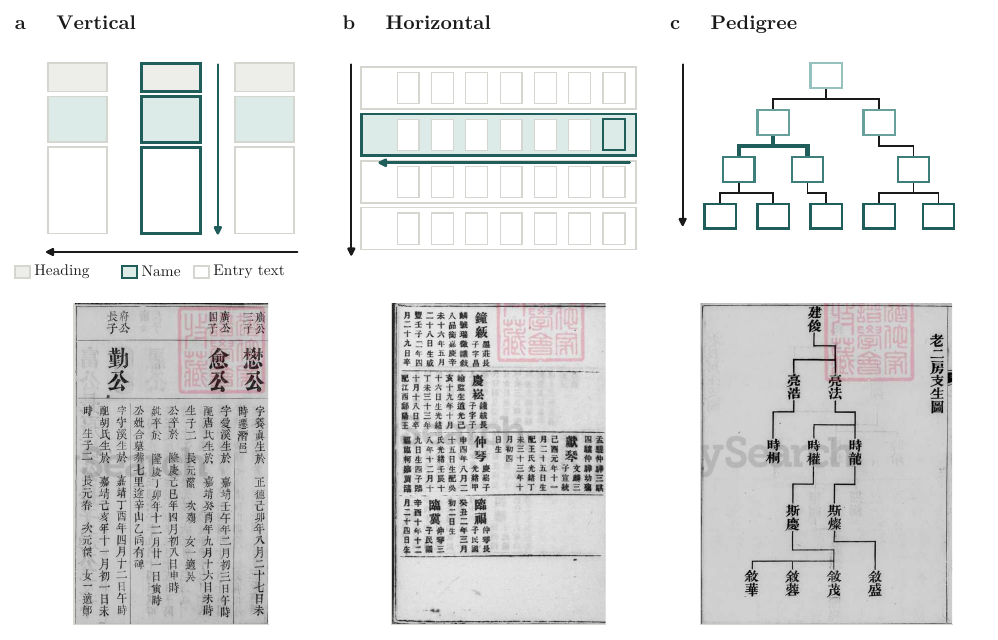}
\caption{Three page designs as diagram (top) and as a real page (below); arrows give the reading order. (a) A man occupies a column. (b) A man occupies a block within a band. (c) Names set in generation layers, with father--son relation drawn as connecting lines. The sources of the images shown are given in Appendix Table~\ref{tab:sources}.}
\label{fig:designs}
\end{figure}

Chinese genealogies, in contrast, cannot be handled by generic decomposition because the organization and reading order of the text depend critically on page layouts. There are three primary page designs, each organizing the page into its own content areas with its own reading order, and each therefore requires a reader of its own. The three layouts are shown in Figure \ref{fig:designs}.

In the vertical page design, a man occupies a column running the full height of the page: a small heading giving his relation to his father, his name below it in large characters, and the rest of his entry in small ones. Columns are read right to left. This design is closest to ordinary Chinese book typography. The horizontal design divides the page into stacked horizontal bands, each holding one generation. A man occupies a block within a band, and his entry never continues into the band below. Reading proceeds right to left within a band, then moves to the band beneath. The number of bands is not fixed. The pedigree design, finally, contains only names, with the father--son relationship indicated by drawn lines rather than written statements.

Assigning each design its own reader, however, is not enough because layout conventions, even within the same design, vary from book to book. Some genealogy compilers interleave designs within a single book, setting one branch's generation tables in horizontal bands while writing prefaces vertically and embedding pedigree charts throughout both. Typographical choices may differ even within one design---a man's name might be positioned above or beside the rest of his entry, and columns may be delineated by printed rules or by whitespace alone.\footnote{A long pedigree may be divided into several charts, and some compilers connect them by repeating the last generation of one chart at the beginning of the next, while others begin with the next generation and identify the fathers in words \citep[pp.~419--422]{wang2023genealogy}.} Since conventions frequently shift between volumes or even adjacent sections of a given book, rules to interpret content cannot scale across the tens of thousands of surviving genealogies. Instead, the reading procedure must determine each page's design and adapt its rules to the conventions of the book at hand, working from the size and position of every character. This is the subject of Section~\ref{sec:stage1}.

\subsection{Unstructured Biographical Entries that Span over Disjoint Pages}
\label{sec:prose}


Once the characters have been placed in reading order, the next challenge is to turn the text into structured records for individual men. This requires correcting OCR errors and identifying the personal details and family relationships embedded in unpunctuated classical Chinese prose. For example, an entry might read: ``Styled Danian, born in the sixteenth year of Qianlong on the ninth day of the eleventh month, married a woman of the Li family, three sons: Xu, Cheng, Yu, buried at the foot of the north hill.'' Such prose lacks a predefined field structure, and even the facts on which a family tree depends---who a man's father was, which sons he had---must be read from running text. 

Much progress has been made in using large language models to extract text from diverse historical documents and organize it into records to build datasets \citep{greif2025mllm,backerperal2025,griesshaber2025patents,vafaie2025}. In those documents, however, the source itself usually marks out each record and indicates how it is to be read (for example as an index card or a table row). In a Chinese genealogy, by contrast, determining where each record begins and ends is harder. For one, ordered text runs from one man's entry into the next, so a boundary drawn in the wrong place either merges two men into one record or divides one man's entry between two. Also, entries do not consistently terminate at page boundaries, and the number of records per page varies significantly; one page might hold a dozen men, while the next has a single lengthy entry.\footnote{An entry routinely spans pages, with transitions often invisible as sentences close cleanly and the subsequent page resumes, for instance, with a man's wives.}  Processing pages independently inevitably truncates entries crossing page breaks, producing records that appear complete but are not, and making it difficult to determine whether the text is a new entry or the continuation of an earlier entry.  

In order to resolve these issues, the procedure we propose corrects for misread characters and divides the text into one record per man. We process consecutive pages in sequence, attaching text at the beginning of each page to the preceding entry when appropriate. This procedure is described in Section~\ref{sec:stage2}.

\subsection{Linking Records Across Individuals}
\label{sec:kinship}

Since genealogies are organized generation by generation, a single man is typically mentioned in several separate entries: in the entry of his father as one of the sons, in his own biographical entry, and in each of his sons' entries. Correctly identifying these references as belonging to the same individual is a well-known problem of historical record linkage, which has recently been studied extensively in the context of 20th century U.S. census records. In particular, the name matching methods of \citet{abramitzky2021} link between 16--30\% of the male population from the census year 1900 to the census year 1910, and linkage rates increase to 25--37\% if one uses additional attributes such as age, place of origin, and name of spouse \citep{Abramitzky2026finding}.\footnote{See also \citet{mandemakers2023,yu2026}.}

In the context of Chinese family genealogies, there may be hundreds or thousands of people in one genealogy, where we know they are all linked in some manner in the family tree. Linking solely on name is clearly insufficient because within a lineage, every man shares the surname, and men of one generation, brothers and cousins alike, often share a generation character, so their given names may differ by only a single character; at the same time, different men may also bear the same complete name.\footnote{Moreover, names are not necessarily internally consistent: a man might appear under his personal name in his own entry, in an abbreviated form among his father's sons, and under a courtesy name in his sons' entries.} OCR can introduce additional name variants, and as Chinese characters are logographic, these variants cannot be resolved as easily as English spelling variations since two visually similar characters may have distinct code points and unrelated pronunciations \citep{yu2026}. Neither is using additional attributes a general fix because the mention of the son in a father's list of sons may carry little beyond a name. Ultimately, an error in a single link can propagate across generations, if all the descendants from one family branch are assigned to another branch. Linkage must therefore be checked for consistency across the entire family tree, rather than assigned one record at a time. 

Unlike census registers, however, the genealogy is fundamentally designed to document descent. Kinship is often stated explicitly, and genealogy books may also contain a pedigree chart showing intergenerational structure, with the father--son relationships at their core. In a \emph{zupu}, whether two mentions refer to the same man can be judged using their immediate family relationships: do the two mentions, for instance, name the same father? Errors in linking can also be detected because two or more links that are each plausible by themselves may be impossible when considered together, either because they create contradictions in ancestry or because they conflict with recorded vital dates. For example, it is impossible for a father to be younger than his son. 

As a consequence, linkage rates from hand-curated \emph{zupu} are higher---often close to 100\%---compared to linkage rates in ex-post linked censuses. This matters particularly for long-term analysis. For example, recent work studying the impact of the fall of the Ming dynasty in Central China retains more than 90\% of its original sample over five generations, compared with the roughly 1\% that would remain under augmented census linking methods.\footnote{\citet{shiue2025place}; computed from the linkage rates in \citet{Abramitzky2026finding} of 0.25 to 0.37, each raised to the power of 4: $0.25^4 =  0.004$ and $0.37^4 = 0.019$; assumes independence across links, and that intergenerational and between-census links are comparable.}

A key goal of the present analysis is to attain linkage rates in automated processing of  \emph{zupu} that match those in currently available hand-curated data sets. To achieve this, our methods identify individuals and reconstruct their relationships using kinship references distributed through the book. We describe this procedure in Section~\ref{sec:stage3}.

\FloatBarrier

\section{Pipeline}
\label{sec:pipeline}

\begin{figure}[p]
\centering
\input{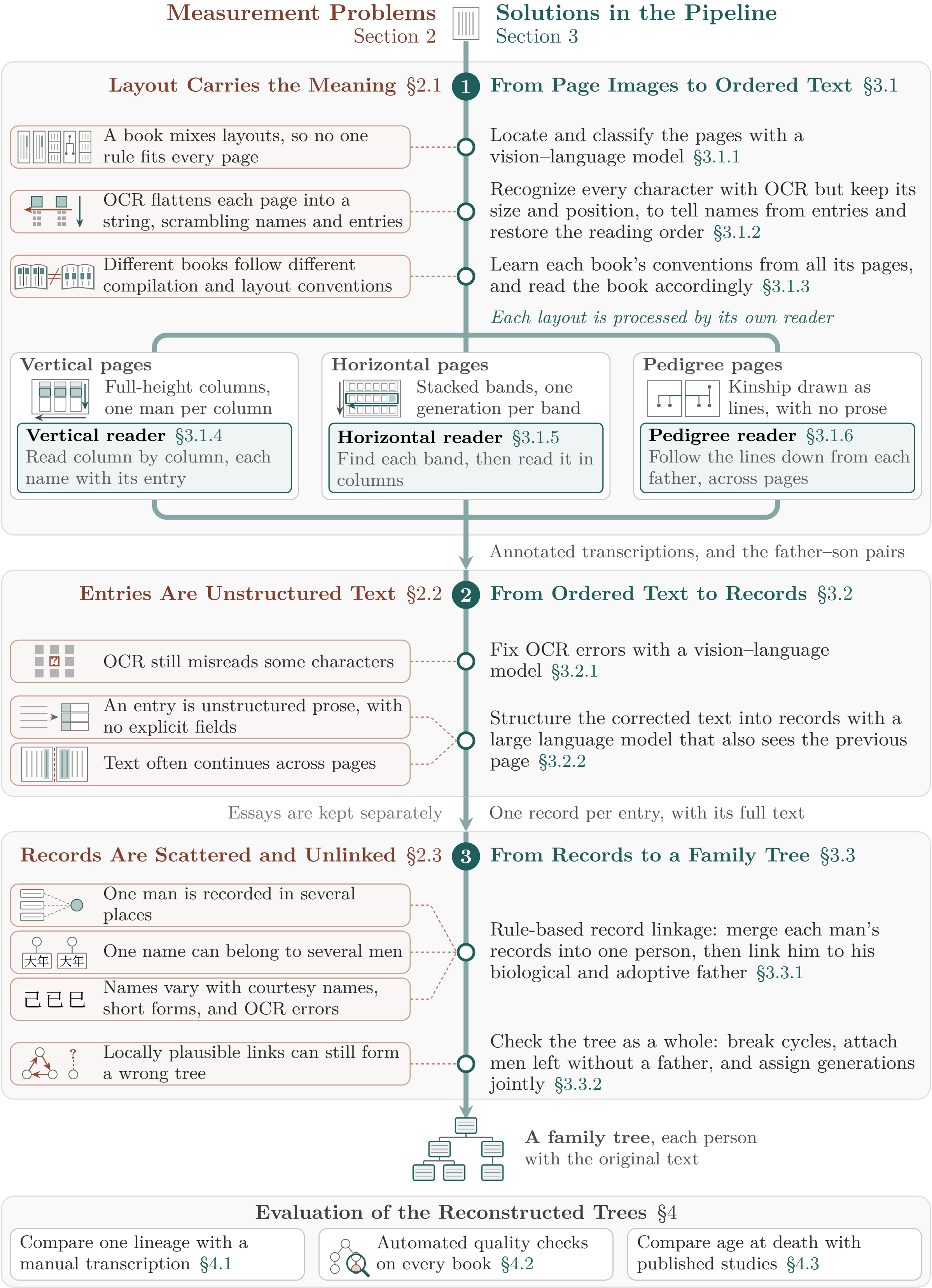}
\caption{The measurement problems of Section~\ref{sec:problems} (left) and the steps of Section~\ref{sec:pipeline} that address them (right). The three stages turn a scanned book into a family tree, which is then evaluated using the three methods described in Section~\ref{sec:evaluation} (bottom).}
\label{fig:pipeline}
\end{figure}

To overcome the aforementioned complexities, our processing is structured into a three-stage pipeline, with each stage specifically designed to resolve one of the identified problems. The first stage turns page images into text in reading order, recovering the information carried by the layout. The second extracts structured records from prose entries that often cross page boundaries. Finally, the third stage reconstructs father--child links from references distributed across the book. Figure~\ref{fig:pipeline} shows how each stage addresses the corresponding problem discussed in Section~\ref{sec:problems}.

\subsection{Stage 1: From Page Images to Ordered Text}
\label{sec:stage1}

A scanned genealogy begins as a sequence of raw page images, where reading order and kinship are encoded in typography, spatial arrangement, and drawn lines rather than in linear text (Section~\ref{sec:layout}). The first stage converts these page images into a uniform annotated transcription for Stage~2, preserving the layout structure alongside the recognized characters.\footnote{The markup follows the Text Encoding Initiative (TEI), the standard for digitized texts in the humanities \citep{teip5}. On vertical and horizontal pages it tags each man's small-type heading, large-type name, and entry text (Figure~\ref{fig:vertical}b) while indexing horizontal bands across page breaks; on pedigree pages it records name boxes and drawn father--son links.} Existing document-digitization pipelines do not transfer directly to this setting. Large-scale historical digitization typically assumes a uniform reading logic across a corpus---either detecting a fixed set of region types or applying a single segmentation scheme \citep{dell2023american,blomqvist2023}. Chinese genealogies, compiled independently by local lineages across China, instead mix distinct page designs across and even within volumes and vary their typographic conventions from book to book, so neither a single layout rule nor an OCR engine's default reading order can recover their structure. Meanwhile, recent work on Chinese historical documents and genealogies stops at page-level region detection and character reading rather than reconstructing structured entries across heterogeneous designs \citep{saini2019icdar,youwang2023,shi2023m5,shi2025}.

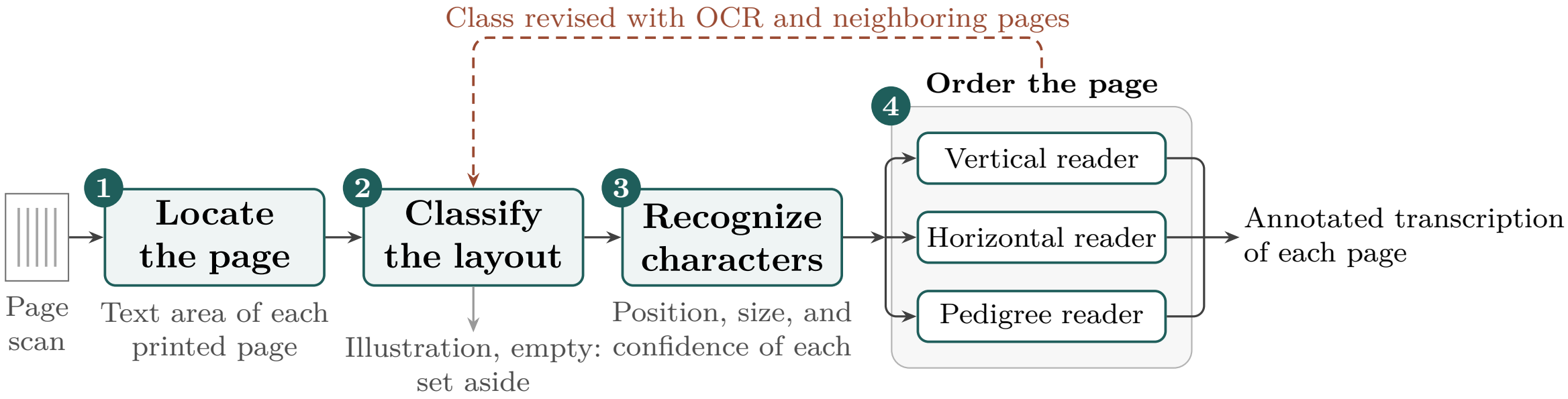
\begin{figure}[t]
\centering
\begin{tikzpicture}[figfont]
  \node[draw=black!55, fill=white, minimum width=.62cm, minimum height=.86cm,
        inner sep=0] (scan) at (0,0) {};
  \foreach \x in {-.18,-.09,0,.09,.18}
    \draw[black!35, line width=.7pt] ([xshift=\x cm, yshift=-.29cm]scan.center)
      -- ([xshift=\x cm, yshift=.29cm]scan.center);
  \node[lbl, below=3pt of scan] {Page\\scan};
  \node[stagestep] (s1) at (1.75,0)  {Locate\\the page};
  \node[stagestep] (s2) at (4.3,0) {Classify\\the layout};
  \node[stagestep] (s3) at (6.85,0)  {Recognize\\characters};
  \node[lbl, below=3pt of s1] {Text area of each\\printed page};
  \node[lbl, below=3pt of s3] {Position, size, and\\confidence of each};
  \foreach \s/\n in {s1/1, s2/2, s3/3}
    \node[badge] at (\s.north west) {\n};
  \node[reader] (rv) at (9.9, .78)  {Vertical reader};
  \node[reader] (rh) at (9.9, 0)    {Horizontal reader};
  \node[reader] (rp) at (9.9,-.78)  {Pedigree reader};
  \begin{scope}[on background layer]
    \node[grp, fit=(rv)(rp)] (g4) {};
  \end{scope}
  \node[badge] at (g4.north west) {4};
  \node[lbl, anchor=south, text=black] (t4) at ([yshift=1pt]g4.north)
    {\textbf{Order the page}};
  \node[outl, anchor=west] (out) at (11.85, 0)
    {Annotated transcription\\of each page};
  \draw[flow] (scan.east) -- (s1.west);
  \draw[flow] (s1.east) -- (s2.west);
  \draw[flow] (s2.east) -- (s3.west);
  \draw[flow] (s3.east) -- ++(.42,0) coordinate (br);
  \draw[flow] (br) |- (rv.west);
  \draw[flow] (br) -- (rh.west);
  \draw[flow] (br) |- (rp.west);
  \draw[flow, -] (rv.east) -| (11.5,0);
  \draw[flow, -] (rp.east) -| (11.5,0);
  \draw[flow] (rh.east) -- (out.west);
  \draw[flow, draw=black!40] (s2.south) -- ++(0,-.45) node[lbl, below]
    {Illustration, empty:\\set aside};
  \draw[feedback] (t4.north) -- ++(0,.3) -| (s2.north)
    node[lbl, text=accent2, pos=.25, above] {Class revised with OCR and neighboring pages};
\end{tikzpicture}
\caption{Stage~1. Pages of the two classes set aside leave at step~2, and the dashed arrow is the revision of Section~\ref{sec:refine}, in which the class is decided again with evidence from steps~3 and~4. The readers' output, an annotated transcription of each page, is the input to Stage~2.}
\label{fig:stage1}
\end{figure}

Stage~1 addresses this challenge by decoupling character recognition from layout reconstruction: we discard the OCR engine's reading order, retain only raw character positions and sizes, adapt automatically to each book's typographic conventions, and route every page to a dedicated reader for its design. The stage proceeds in four steps (Figure~\ref{fig:stage1}): locating and classifying each page, recognizing its characters, estimating book-level parameters, and ordering each page with its corresponding reader (model specifications and book-level statistics in Appendix~\ref{app:stage1}).

\FloatBarrier

\subsubsection{Locating and Classifying Pages}
\label{sec:pagedetect}
\label{sec:classify}
\label{sec:refine}

We sort each page into one of five classes. Three correspond to the page designs of Section~\ref{sec:layout} and are passed to their readers: vertical, horizontal, and pedigree.\footnote{Rare non-standard layouts---such as pedigrees drawn with curved rather than orthogonal lines---fall outside these three readers. Rather than failing silently, books whose layout cannot be recovered cleanly are flagged and localized downstream by our automated quality diagnostics (Section~\ref{sec:labelfree}).} The other two, illustration and empty, are set aside. Most of these classes are easy to distinguish visually, but vertical and horizontal pages both contain dense text, and their most salient visual cue---the printed lines dividing the bands---is unreliable: some books print them faintly or break them, and others separate the bands by whitespace alone. What separates the two designs is semantic: whether a man's entry runs the full height of the page or is confined to a horizontal band. Deciding this requires reading enough of the text to see where an entry ends, which a conventional image classifier cannot do. We therefore fine-tune a vision--language model on hand-labeled pages to both classify each page's design and return a bounding box around its printed text area.\footnote{We fine-tune Qwen3.5-4B with low-rank adaptation \citep{hu2022lora}; training data and held-out accuracy are reported in Table~\ref{tab:stage1models}.}

Because single-page classification can still be uncertain on ambiguous pages, we treat the model's initial label as provisional and revise low-confidence assignments using book-level context from later steps (Figure~\ref{fig:stage1}). Compilers do not typically switch designs from page to page---a single page labeled vertical with low confidence in the middle of a long run of horizontal pages is likely to be a misclassification, so combining the model's class probabilities with neighboring page labels resolves these ambiguities.

\subsubsection{Recognizing Characters}
\label{sec:ocr}
\label{sec:shared}
\label{sec:readers}

Because our readers reconstruct text from character geometry rather than from an OCR engine's built-in reading order, what we require from OCR is the position, size, identity, and confidence of every detected character. General-purpose engines typically return text already linearized without knowledge of the genealogy's layout, and once characters are concatenated in the wrong order, layout-encoded entry boundaries are lost. We therefore use an OCR engine specialized for Chinese historical documents that exposes per-character bounding boxes and confidences.\footnote{We use GJ.cool (\url{https://gj.cool/}), rather than general-purpose engines such as PaddleOCR or DeepSeek-OCR whose outputs are pre-ordered or trained on modern text; any historical OCR engine returning per-character boxes and confidences can be substituted.}

\begin{figure}[t]
\centering
\includegraphics[width=\textwidth]{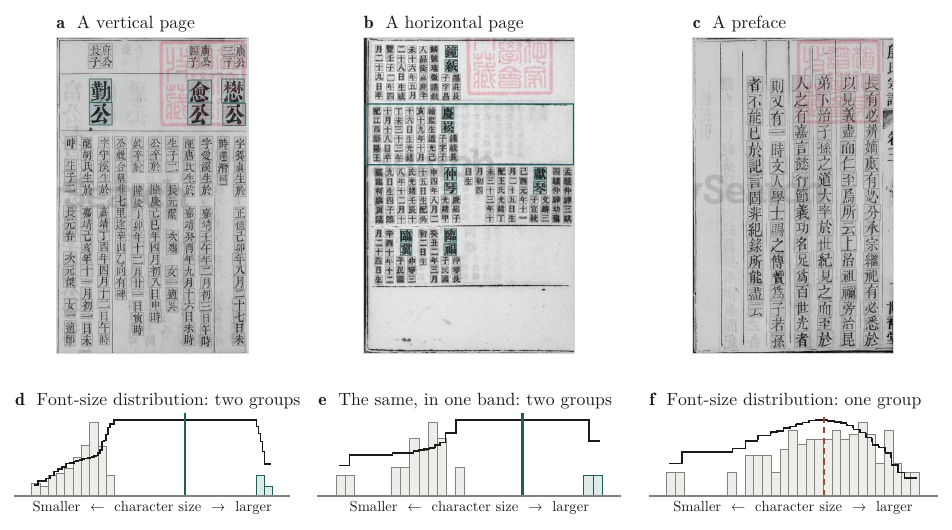}
\caption{Dividing a page's characters by size. Characters in the larger class are outlined in the accent color; the cut is made once per page on the vertical page (a, c) and once per band on the horizontal page (b). (d--f) The size distribution on which each cut is computed, with counts on a square-root scale. The black line is the between-class variance of every possible cut and the vertical line the cut chosen; on the preface the cut (dashed) separates groups too similar in size, and the page is left undivided.}
\label{fig:preprocess}
\end{figure}

Every reader begins by splitting the characters on a page into two size classes, exploiting a convention shared across all three designs (Section~\ref{sec:layout}): a man's entry is headed by his name in markedly larger type, so size alone locates where each entry begins. We find the split locally---per page, or per band on a horizontal page, since type size varies across sections of a book---using Otsu's thresholding method \citep{otsu1979} (Figure~\ref{fig:preprocess}).\footnote{Character size is measured as the square root of bounding-box area; Otsu's method selects the threshold maximizing size-weighted between-class variance. To leave single-size prose pages such as prefaces undivided (Figure~\ref{fig:preprocess}c,f), the split is skipped whenever the two resulting groups differ by less than 20\,\% in mean size.} Because names are much larger than body text, any cut in the wide gap between the two modes yields the same partition, while the safeguard for uniform-size pages allows the same operation to run across the entire book without knowing in advance which pages carry entries and which carry prose.

\subsubsection{Book-Level Parameters}
\label{sec:booklevel}

Some conventions of a book are fixed once, either by its compiler or by its digitizer, and applied uniformly throughout---such as whether each scan holds one printed page or two facing pages, or whether a man's name is set at the right-hand edge of his entry or centered (Section~\ref{sec:vertical}). Because a single page rarely reveals such conventions reliably, we adapt each reader automatically to its volume by computing one inexpensive summary statistic across all pages of the book. For each binary convention, the statistic's distribution across books is sharply bimodal with a wide empty gap between the two modes, allowing the book to be classified without manual per-book configuration (Table~\ref{tab:booklevel}).

\subsubsection{Reading Vertical Pages}
\label{sec:vertical}

\begin{figure}[tbp]
\centering
\input{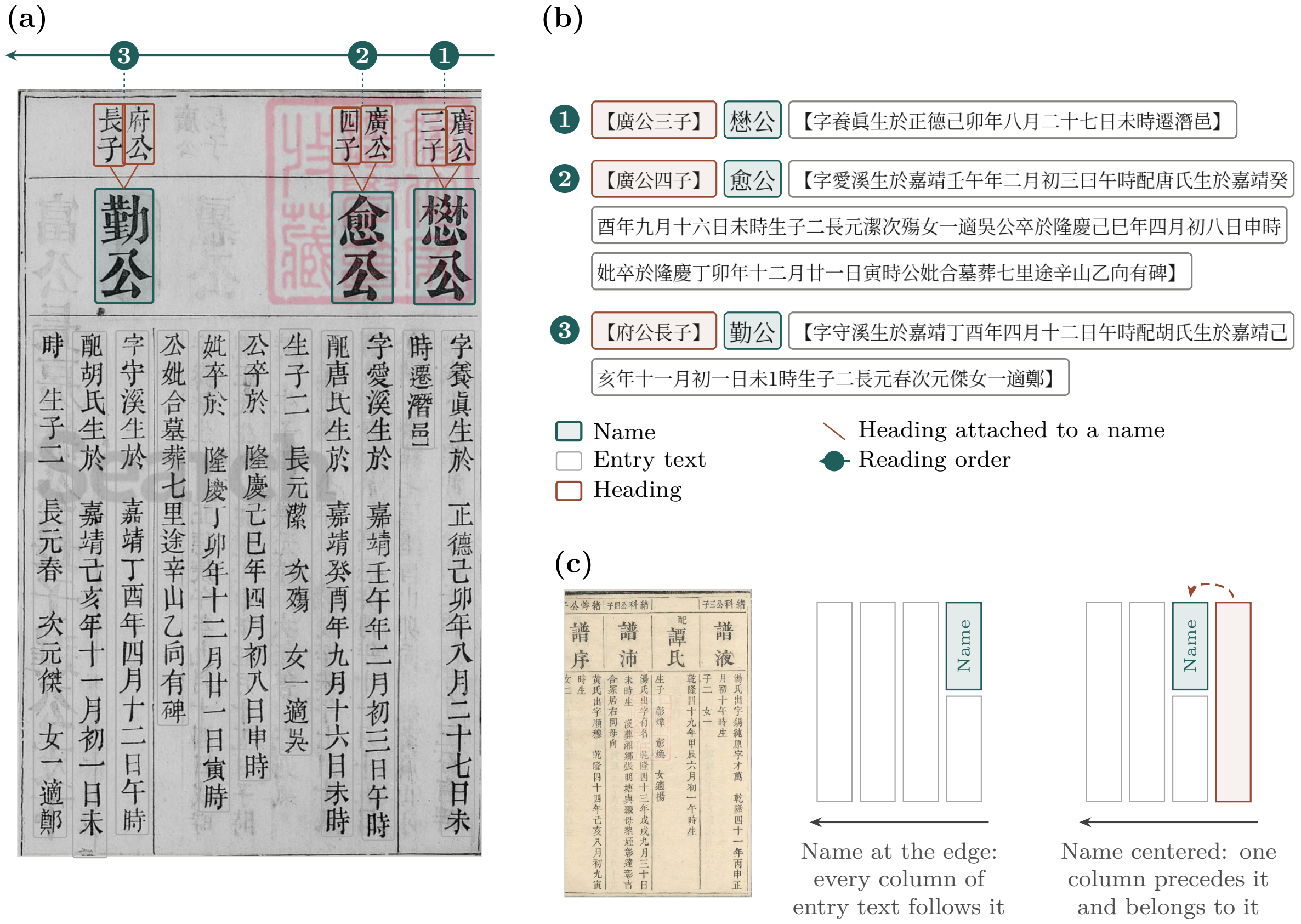}
\caption{Reading a vertical page. (a) A page as the reader sees it, with names highlighted in green, heading fragments outlined in red and joined by lines to the name they belong to, and the remaining entry text in gray; the numbered circles give the order in which the entries are returned. (b) The annotated transcription returned for this page, with one numbered entry per line: each entry places the heading before the name and the entry text after it, with both small-type parts marked accordingly. (c) The two conventions for placing a man's name in his block---at its right-hand edge, as in (a), or centered.}
\label{fig:vertical}
\end{figure}

A vertical page follows the reading order of ordinary Chinese book typography, running top to bottom within each column and right to left across columns. Beyond ordering the columns, the reader must determine which characters form a man's heading, his name, and the body of his entry, returning an annotated transcription in which each entry's heading, name, and biographical text are labeled in sequence (Figure~\ref{fig:vertical}).

The first difficulty concerns headings. A heading that continues past its name is set as several short columns flanking the name, so two or three small columns may belong to one name (Figure~\ref{fig:vertical}a). Reading order is no guide here, because a fragment set to the left of a name follows it in the text yet belongs to the entry the name heads. We therefore attach each fragment to the name nearest to it horizontally.

The second difficulty is the position of the name within its block, a layout convention of the book. Most books set a man's name at the right-hand edge of his block, so that the name is read first and the entry follows; some instead center the name and leave one column of entry text to its right (Figure~\ref{fig:vertical}c). Read strictly right to left, that right-hand column would be attached to the previous man, so every entry in the book would lose its opening and acquire the end of its neighbor. The convention is therefore determined once for the whole book as a book-level parameter (Section~\ref{sec:booklevel}), and in a book that centers its names, the reader attaches that column to the name immediately to its left.

\FloatBarrier

\subsubsection{Reading Horizontal Pages}
\label{sec:horizontal}

\begin{figure}[t]
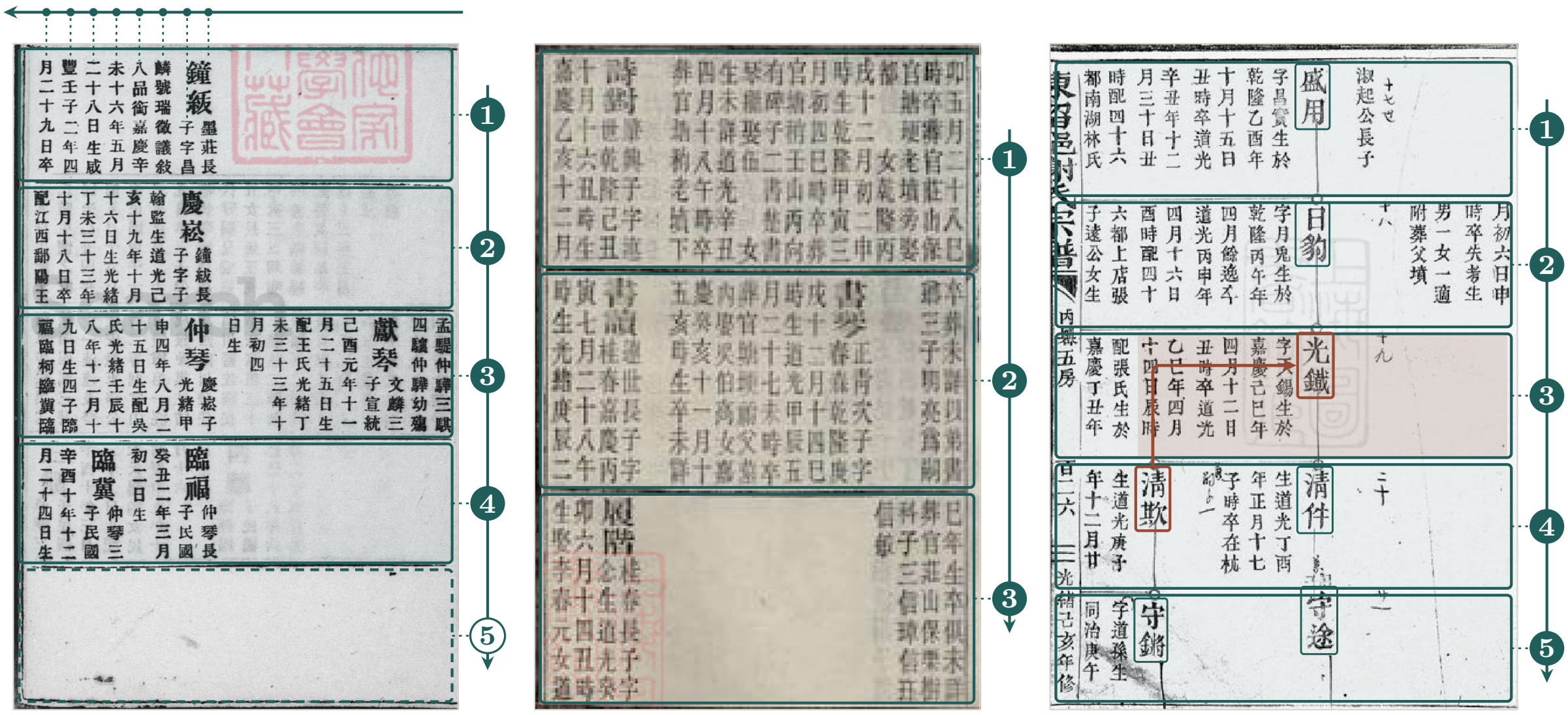

\centering
\begin{subfigure}[t]{0.33\textwidth}
\centering
\input{figures/fig_horizontal_ma.tex}%
\caption{Five bands, one of them blank}
\end{subfigure}\hfill
\begin{subfigure}[t]{0.33\textwidth}
\centering
\input{figures/fig_horizontal_ye.tex}%
\caption{Three bands}
\end{subfigure}\hfill
\begin{subfigure}[t]{0.33\textwidth}
\centering
\input{figures/fig_horizontal_xie.tex}%
\caption{Kinship drawn, not written}
\end{subfigure}
\caption{Reading a horizontal page, on three books. Each band is outlined and numbered in the order it is returned, and the dots above (a) show the order of the columns within the first band; the dashed band in (a) carries no text but still occupies its position in the stack. In (c), parentage is indicated only by drawn lines and is recovered from position: for the son outlined in red in band~4, the shaded region at or to his right in band~3 is searched, and the arrow points to the nearest man there as his father.}
\label{fig:horizontal}
\end{figure}

On a horizontal page each man occupies a block within a band: reading runs right to left within the band, and an entry never continues into the band below. Reading such a page therefore depends on locating the bands, which the character stream does not indicate. The printed rules between bands are often faint, broken or absent, and the number of bands varies from book to book (Figure~\ref{fig:horizontal}), so neither the rules nor a fixed template can be relied on. What remains constant is the visual pattern of a band itself---a stripe of text set apart from the stripes above and below---so we treat each band as an object to be detected visually rather than relying on printed rules.\footnote{We train a YOLOv8 object detector \citep{jocher2023} on hand-labeled pages augmented with border erasure so that it finds bands even when printed rules are faint or absent (Table~\ref{tab:stage1models}; Figure~\ref{fig:augment}).}

A band that carries no text is invisible to the detector, yet it still occupies a position in the stack (Figure~\ref{fig:horizontal}a). Because later stages join bands across pages by their index, we repair bands that the detector has split or merged, extend the stack to the edges of the page, and fill any remaining interior gap with a band of the book's typical height. Each character is then assigned to its band, and each band is read as a vertical page is read. The bands are returned separately, each with its index, rather than concatenated, because an entry routinely continues into the same band of the following page.

Some books combine the horizontal design with a pedigree, following the classical tabular styles of Ouyang Xiu and Su Xun: each band holds one generation, a man's entry is set beside his name, and a line drawn from a father down to the band below joins him to his sons \citep[pp.~416--417]{wang2023genealogy}. On such pages the entries often do not name the father or sons, so the relation exists only in the drawing (Figure~\ref{fig:horizontal}c). We do not trace these lines directly, because lines running through dense text cannot be detected reliably. Instead, we exploit a strict drawing convention. A son is always placed directly below or to the left of his father, never to his right. Once the records of these pages have been made (Section~\ref{sec:stage2}), each man is therefore given as father the nearest man in the band above who stands at or to the right of him or, if there is none on the page, the leftmost man of that band on the preceding page. In all cases, a father named in an entry takes precedence over one inferred from position, and we retain the positional links only when they are consistent with the relationships stated in the text.

\subsubsection{Reading Pedigree Pages}
\label{sec:pedigree}

\begin{figure}[tbp]
\centering
\includegraphics[width=\textwidth]{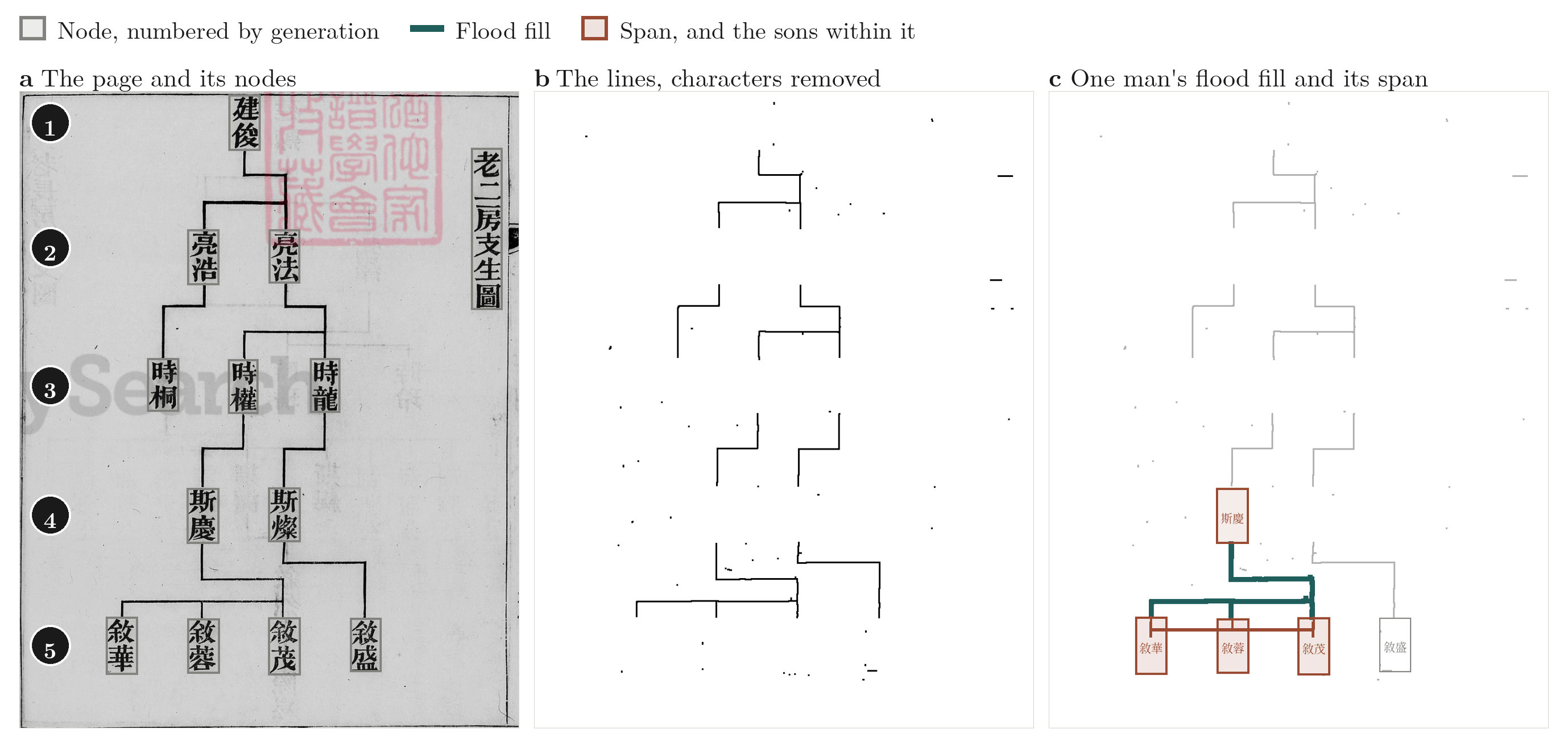}\\[6pt]
\includegraphics[width=\textwidth]{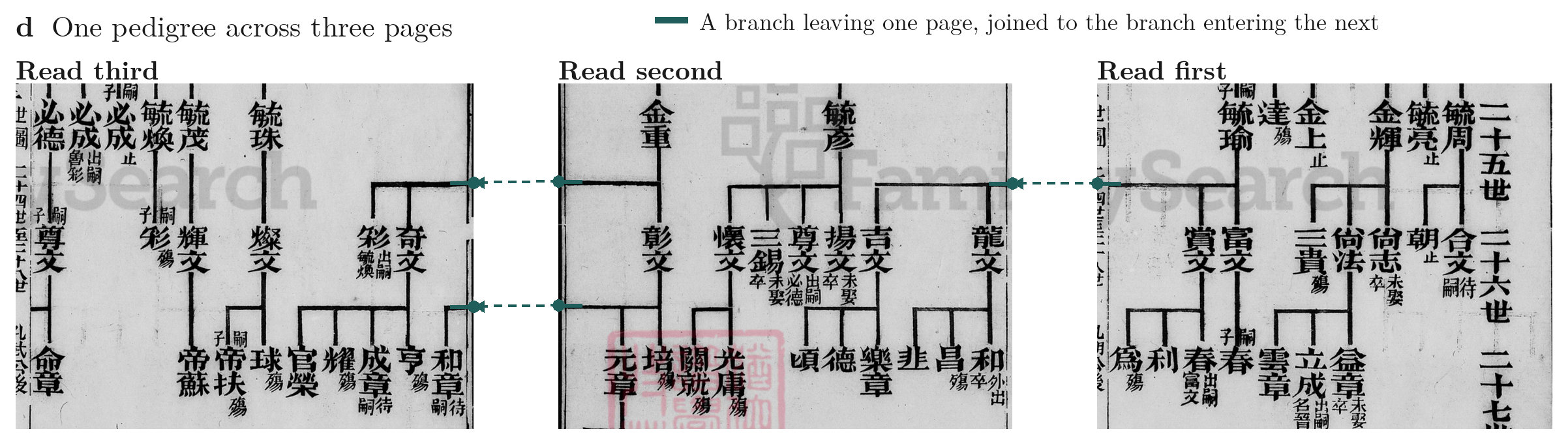}
\caption{Recovering kinship from a pedigree. (a) Nodes numbered by generation layer. (b) The lines alone, with the characters removed and the lines thinned to one pixel. (c) One man's flood fill and the span it defines, which contains three sons of the next layer and excludes a fourth. (d) A pedigree continued across three pages, read right to left and shown only in the rows where its branches cross the margins: each branch that leaves a page at its left margin is joined to the branch that enters the next page at its right margin at a similar height.}
\label{fig:pedigree}
\label{fig:crosspage}
\end{figure}

A pedigree page carries names and almost no prose, and its father--son relations are drawn as lines rather than written in words, so no reading order can recover them. The pedigree reader therefore traces the lines on the page image and returns the text of every name box together with the father--son links that connect them (Figure~\ref{fig:pedigree}). It first builds a node for each name, sorts the nodes into generation layers---the horizontal rows in which a pedigree sets the men of one generation---and then isolates the connecting lines by masking out the characters.

The relations are recovered by flood-filling the lines from each man.\footnote{Flood-filling is an image-processing algorithm that starts at a seed pixel and traverses all connected foreground pixels; restricting traversal to move horizontally and downward traces only the connecting bracket beneath a father's name.} The key insight is that the bracket's geometry identifies the sons without requiring any written kinship statements. A father is connected to his sons by a branching bracket: a line drops from his name, spreads horizontally to pass above each son, and descends to each son's name. The reader therefore starts the fill immediately below a man's name and lets it follow the lines in every direction except upward---never rising above the name it started from. The fill then covers only his own bracket; it cannot climb into his father's bracket, since a father is always drawn above his sons, and it cannot reach a brother's bracket, which is cut off by the same horizontal line. The leftmost and rightmost points reached by the fill define the two ends of his bracket, and every node in the next generation layer within that span is taken to be his son.

A large pedigree often extends over several pages. Because these books are read right to left, a branch leaves a page at its left margin and arrives on the next page at its right margin. We therefore record every line that crosses either margin together with the height at which it crosses. Matching the exits of one page against the entries of the next allows the reader to recover links that are not visible in either page alone (Figure~\ref{fig:pedigree}d). The generation layers have a further use: members of the same generation in a lineage often share a character in their personal names, so the layers also reproduce the lineage's sequence of generation characters, which Stage~3 (Section~\ref{sec:repair}) uses to assign generations.

\FloatBarrier

\subsection{Stage 2: From Ordered Text to Records}
\label{sec:stage2}

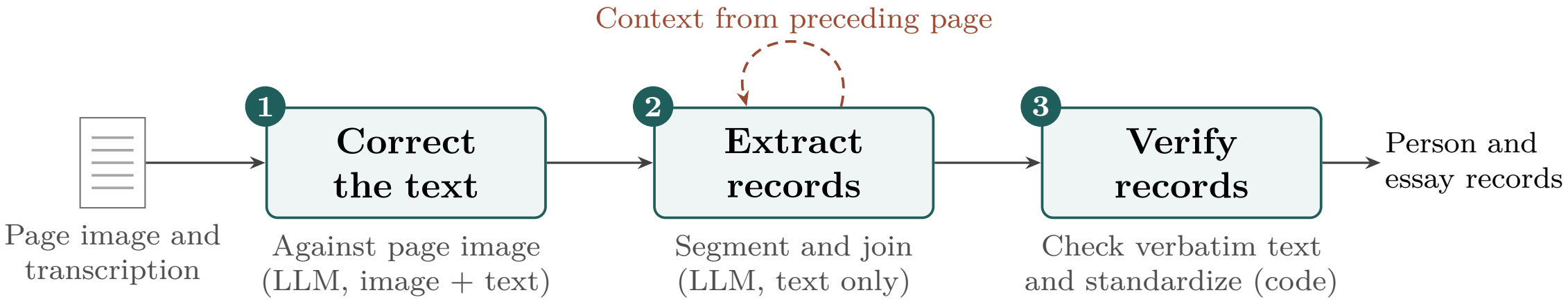
\begin{figure}[t]
\centering
\begin{tikzpicture}[figfont,
  step2/.style={stagestep, text width=2.45cm, minimum height=1.05cm}]
  \node[draw=black!55, fill=white, minimum width=.62cm, minimum height=.86cm,
        inner sep=0] (in) at (0,0) {};
  \foreach \y in {-.24,-.12,0,.12,.24}
    \draw[black!35, line width=.7pt] ([xshift=-.2cm, yshift=\y cm]in.center)
      -- ([xshift=.2cm, yshift=\y cm]in.center);
  \node[lbl, below=3pt of in] {Page image and\\transcription};
  \node[step2] (c) at (2.8,0)  {Correct\\the text};
  \node[step2] (e) at (6.5,0)  {Extract\\records};
  \node[step2] (v) at (10.2,0) {Verify\\records};
  \foreach \s/\n in {c/1, e/2, v/3}
    \node[badge] at (\s.north west) {\n};
  \node[lbl, below=3pt of c] {Against page image\\(LLM, image + text)};
  \node[lbl, below=3pt of e] {Segment and join\\(LLM, text only)};
  \node[lbl, below=3pt of v] {Check verbatim text\\and standardize (code)};
  \node[outl, anchor=west] (out) at (12.1,0) {Person and\\essay records};
  \draw[flow] (in.east) -- (c.west);
  \draw[flow] (c.east) -- (e.west);
  \draw[flow] (e.east) -- (v.west);
  \draw[flow] (v.east) -- (out.west);
  \draw[feedback] ([xshift=.45cm]e.north) to[out=75, in=105, looseness=2.4]
    node[lbl, text=accent2, above=1pt, pos=.5] {Context from preceding page}
    ([xshift=-.45cm]e.north);
\end{tikzpicture}
\caption{Stage~2. Each page passes through visual post-correction, structured extraction (carrying context from the preceding page to join split entries across page breaks), and deterministic verification and date standardization.}
\label{fig:stage2}
\end{figure}

Stage~1 delivers each page as an annotated transcription, organized by page rather than by person. The two difficulties of Section~\ref{sec:prose} remain: each entry is unpunctuated classical Chinese prose from which names and kin must be parsed, and entries routinely break across pages. Fixed rules cannot parse such prose. Following recent work that applies multimodal language models to OCR post-correction \citep{greif2025mllm} and structured information extraction from historical archives \citep{vafaie2025,griesshaber2025patents}, we use a multimodal large language model (LLM) in two passes (Figure~\ref{fig:stage2}).\footnote{We use Gemini~3.8 Flash, which accepts both image and text inputs, though any model with comparable vision and language capabilities can be substituted. The instructions and guardrails for each LLM step are summarized in Appendix~\ref{app:prompts}.} In the first pass, the model receives each page image alongside its annotated transcription to correct remaining OCR and reading-order errors (Section~\ref{sec:correct}); in the second pass, it operates on the corrected text alone to extract structured person records and join entries split across page breaks (Section~\ref{sec:record}). Separating visual post-correction from text-only extraction keeps recognition and ordering errors from propagating into the structured fields. To guard against hallucination \citep{huang2025hallucination}, we pair the LLM with deterministic verification: extracted attributes such as generation numbers or adoptions are retained only when their supporting phrase appears verbatim in the entry, and any text absent from the source is removed (Appendix~\ref{app:stage2}).

\subsubsection{Correcting the Text Against the Page}
\label{sec:correct}

In the first pass, we address two kinds of errors that remain in the annotated transcription from Stage~1, neither of which can be repaired from the characters alone. The OCR engine may misread a character or return alternatives for an uncertain one, and where character positions are ambiguous, the reader may interleave two passages in the wrong order. Resolving both requires reading the prose in context, so we pass each page image and its annotated transcription to the LLM for post-correction. The model resolves uncertain characters and untangles interleaved columns, but is strictly prohibited from adding characters absent from the OCR output or extending a passage beyond the page.

\subsubsection{Dividing the Text into Records}
\label{sec:record}
\label{sec:continuation}

In the second pass, the LLM divides the corrected text into person records for lineage members and essay records for prefaces, biographies, and other prose. Table~\ref{tab:schema} lists the fields of a person record. Alongside the extracted fields, the LLM copies the complete text of the entry verbatim into the record so that every extracted attribute can subsequently be verified against its source text.

\begin{table}[t]
\centering
\small
\caption{The fields of a person record. Every field is read by the LLM from the entry, except those marked $^\ast$, which are supplied by code.}
\label{tab:schema}
\begin{tabular}{@{}p{0.24\textwidth}p{0.70\textwidth}@{}}
\toprule
Field & Content \\
\midrule
\multicolumn{2}{@{}l}{\emph{Names}, $\text{names}(v)$} \\
\quad Name & The individual's personal name (\term{hui}{諱}), or the title of a stand-alone entry \\
\quad Aliases & Courtesy and style names (\term{zi}{字}, \term{hao}{號}), without their prefixes \\
\multicolumn{2}{@{}l}{\emph{Stated kinship}, $\text{kin}(v)$} \\
\quad Father & The biological father's name as cited in the entry \\
\quad Adoptive father & The father by adoption, where the entry names one \\
\quad Sons & The sons' names as printed, including adopted heirs \\
\quad Adoption events & Each adoption stated in the entry: child, biological father,
  adoptive father, and the phrase of the entry that states it \\
\quad Generation & The generation number, only where the entry states it with the word
  \emph{shi}~\zh{世} \\
\quad Birth order & The man's birth rank among his own father's sons (e.g., eldest, second, third son) \\
\quad Order name & The man's lineage-wide rank identifier (\term{hangdi}{行第}), used in some books to number all same-generation cousins by combining a generation character with a numeral \\
\multicolumn{2}{@{}l}{\emph{Dates}} \\
\quad Birth/death dates$^\ast$ & Numerical calendar years (and months, where stated), mapped from parsed reign titles and sexagenary cycles \\
\multicolumn{2}{@{}l}{\emph{Text and provenance}, $t(v)$ and $p(v)$} \\
\quad Bio & The complete original text of the entry, copied verbatim; a record from a pedigree, which has no prose, carries only the names and notes the pedigree prints \\
\quad Source pages$^\ast$ & Every page from which the record draws text \\
\bottomrule
\end{tabular}
\end{table}

Within a page, the continuous text stream must first be segmented into individual entries. Stage~1's annotations already mark these boundaries by distinguishing each man's name from his heading and entry text (Figure~\ref{fig:vertical}b). Guided by these markers, the LLM starts a new person record at each name (or an essay record at an essay title) and groups all text up to the next head name into that record. On a pedigree page, each person record is constructed directly from the name boxes and father--son links.

Across pages, entries split by a page break must be joined back together. The LLM processes the book sequentially, receiving each page alongside the trailing text of the records extracted from the preceding page (Figure~\ref{fig:stage2}). From this input, it distinguishes new entries that begin on the current page from passages that resume an unfinished record from the page before. Any resumed passage is merged back into the preceding record, updating its text and extracted fields.

Whether a page opens by extending an unfinished record from the preceding page is the central decision of this pass, and the prompt guides the LLM through a sequence of tests. The first is grammatical: the page completes a sentence cut off at the foot of the preceding page. The second is structural: an entry presents its information in a near-fixed order---from names and dates to spouses and sons---so if the last entry of the preceding page stopped mid-sequence and the new page opens with the next part, the entry is unfinished even when the page break falls cleanly between clauses. Conversely, an entry is not extended if the page opens with a new title or a new person's heading, or if the preceding record ended with a closing formula or dated signature.

Once entries are assembled into complete records, we standardize their birth and death dates. In the original entries, dates are expressed in varied prose using imperial reign titles, sexagenary cycles, and traditional month names. The LLM parses these date expressions into a standardized format, and deterministic code maps them through a historical reign table into numerical calendar years.

\FloatBarrier

\subsection{Stage 3: From Records to a Family Tree}
\label{sec:stage3}

The records produced by Stage~2 belong to pages, not to people. The third stage resolves them into distinct individuals, recovers the biological and adoptive father--child relations between them, and assigns each person to a generation (Section~\ref{sec:kinship}). Traditional approaches to historical record linkage \citep{abramitzky2021} and automated family reconstitution \citep{dillon2018,vezinabournival2020,mandemakers2023} rely on deterministic rules that prioritize precision and keep every link traceable to its source evidence, yet fixed rules alone struggle when resolving namesakes, adoptions, or unlinked entries requires reading classical Chinese prose in context. Stage~3 therefore combines rule-based record linkage with targeted LLM disambiguation: deterministic rules handle clear-cut matches uniformly and narrow ambiguous cases to a small set of plausible candidates, while the LLM reads the full biographical prose to resolve the hard cases that rules cannot decide (Figure~\ref{fig:stage3}; scoring rules and prompt summaries in Appendices~\ref{app:stage3} and~\ref{app:prompts}). The stage proceeds in two parts: local rule-based record linkage (Section~\ref{sec:merge}), followed by a global tree check that repairs structural inconsistencies and assigns generations jointly across the book (Section~\ref{sec:repair}).

\begin{figure}[t]
\centering
\begin{tikzpicture}[figfont,
  step3/.style={stagestep, text width=2.15cm, minimum height=1.05cm},
  llmtag/.style={draw=accent2!80, fill=accent2!6, text=accent2!85!black,
    rounded corners=2pt, font=\scriptsize, align=center, inner xsep=3pt, inner ysep=1.8pt,
    anchor=south}]
  \node[draw=black!55, fill=white, minimum width=.62cm, minimum height=.86cm,
        inner sep=0] (in) at (0,0) {};
  \foreach \y in {-.24,-.12,0,.12,.24}
    \draw[black!35, line width=.7pt] ([xshift=-.2cm, yshift=\y cm]in.center)
      -- ([xshift=.2cm, yshift=\y cm]in.center);
  \node[lbl, below=3pt of in] {Person\\records};
  \node[step3] (m) at (2.15,0)  {Merge\\records};
  \node[step3] (f) at (5.15,0)  {Link\\fathers};
  \node[step3] (r) at (8.15,0)  {Repair\\the tree};
  \node[step3] (g) at (11.15,0) {Assign\\generations};
  \foreach \s/\n in {m/1, f/2, r/3, g/4}
    \node[badge] at (\s.north west) {\n};
  \node[lbl, below=3pt of m] {Consolidate\\duplicate entries};
  \node[lbl, below=3pt of f] {Rank candidates;\\veto contradictions};
  \node[lbl, below=3pt of r] {Break cycles; attach\\unlinked men};
  \node[lbl, below=3pt of g] {Jointly across\\the book};
  \node[outl, anchor=west] (out) at (12.85,0) {Family\\tree};
  \node[llmtag] (tm) at ([yshift=6pt]m.north) {LLM resolves\\ambiguous namesakes};
  \node[llmtag] (tr) at ([xshift=-.32cm, yshift=6pt]r.north) {LLM reviews\\unlinked men};
  \draw[flow] (in.east) -- (m.west);
  \foreach \a/\b in {m/f, f/r, r/g} \draw[flow] (\a.east) -- (\b.west);
  \draw[flow] (g.east) -- (out.west);
  \draw[feedback] (g.north) to[out=90, in=65, looseness=1.5]
    node[lbl, text=accent2, above=1.5pt, xshift=10pt, pos=.42] {Updated after each repair}
    ([xshift=-.04cm]r.north east);
\end{tikzpicture}
\caption{Stage~3. Records are merged into persons, linked to fathers, and repaired at the tree level. Deterministic rules govern every step, with the LLM assisting on the two prose-level ambiguities marked above; generations are updated after every repair.}
\label{fig:stage3}
\end{figure}
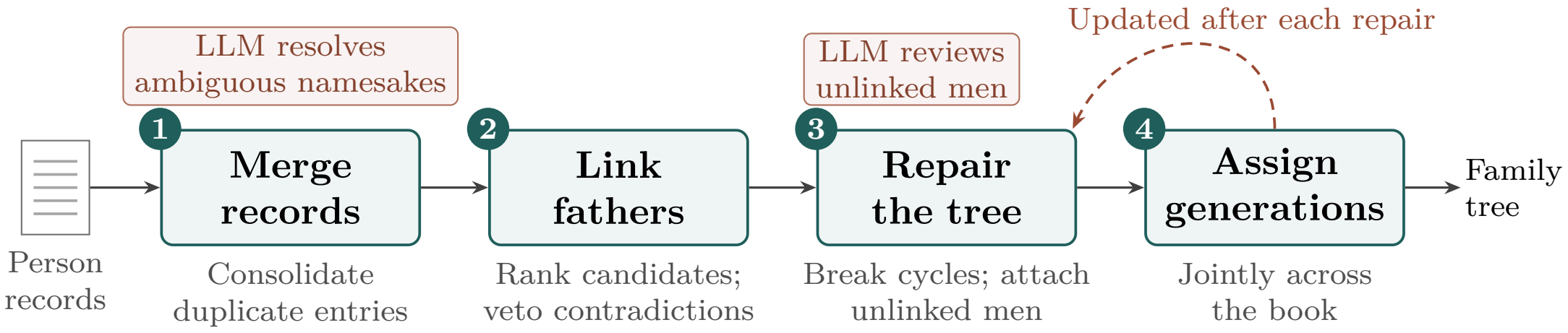

\subsubsection{Rule-Based Record Linkage}
\label{sec:merge}

Record linkage answers two questions in turn: which records describe the same man, so that they can be merged into a single person, and who each man's father is. Both decisions rely on the evidence extracted in Stage~2---names, kinship stated in prose or drawn in a pedigree, and standardized birth and death dates.

The first task is to merge multiple records of the same man. Many genealogies record a lineage twice---once in a pedigree and once in a biographical register---generating duplicate entries for the same individual. Because names may repeat within a lineage, matching on personal name alone produces false merges; as in historical record linkage more generally, distinguishing namesakes requires corroborating biographical and kinship information \citep{Abramitzky2026finding}. We therefore merge two records of the same name only when the book corroborates that they refer to one person---for instance, by naming the same father (in prose or via a pedigree line), sharing a son, or mentioning the same courtesy name---and require pairwise compatibility whenever more than two records are clustered together.

Records of the same name that cite different fathers require special care, because different stated fathers do not always indicate different men: a pedigree often places an adopted heir under his adoptive father while his biographical entry names his biological father. Such records are still merged if the father named in one is recorded as the adoptive father in the other, or if they share sons or courtesy names; a merge is vetoed only on direct contradictions such as mutually exclusive courtesy names or incompatible dates. When three or more records share a name and cannot be resolved by these rules, we pass their entries to the LLM to partition them into distinct persons based on the full prose.

Once records are consolidated into persons, the second task is to link each man to his father. Because parentage is recorded from both sides, a man whose own entry names no father can still be linked if a father's entry lists him as a son. When several men in the lineage share that name, however, we cannot tell which of them the father's list refers to. We therefore infer a father from a list of sons only when the name is unambiguous on both sides---only one father lists that son (not already matched to another man), and only one unlinked man in the book carries that name.

When a man's record cites his father, the cited name sometimes differs from the father's primary personal name because of a courtesy name, an abbreviated form, or an OCR error. We therefore search for candidate fathers in four tiers of decreasing specificity: first by exact personal name, then by courtesy name, then by a unique partial name containing the cited characters for abbreviated references, and finally by visual character similarity measured via stroke-based embeddings \citep{yu2026} for OCR misreadings. 

Finally, because even an exact name match may correspond to several men in the lineage, we rank rival candidate fathers using a tiered scoring system paired with hard demographic vetoes, a standard design in historical record linkage and family reconstitution \citep{abramitzky2021,mandemakers2023}. Rather than relying on arbitrary point values, the scoring reflects a clear hierarchy of corroborating evidence: direct two-sided confirmation from the candidate's list of sons carries the highest priority, followed by an exact one-generation difference, plausible father--son birth spacing, and secondary mentions of brothers or courtesy names. Conversely, hard vetoes eliminate any candidate implying a chronological or genealogical contradiction---an implausible generation gap, a shared generation character indicating that the two men belong to the same generation, or impossible birth and death intervals (Table~\ref{tab:score}). Each man is linked to his highest-scoring non-vetoed candidate, or left unlinked for the global check if top candidates tie on weak evidence.

\subsubsection{Checking the Tree as a Whole}
\label{sec:repair}

As noted in automated genealogy reconstruction \citep{milani2011,embley2021,mandemakers2023}, locally plausible pairwise links do not guarantee a globally valid tree (Section~\ref{sec:kinship}). We therefore inspect and repair the reconstructed graph as a whole. First, we sever structurally or chronologically impossible links: any cycle in which a man becomes his own ancestor is broken by removing the link with the weakest generation fit, and any link that places a father implausibly later than his descendants is cut.\footnote{On a tie in generation fit, the LLM selects the link least supported by the entry text.} Second, we reconsider non-founder men left without a father: those appearing uniquely in a single father's list of sons are attached directly, while for remaining unlinked men we gather non-vetoed candidate fathers from the generation above and ask the LLM to read their entries and either attach the man as a biological or adoptive son, discard the record as a non-member, or leave him unattached.

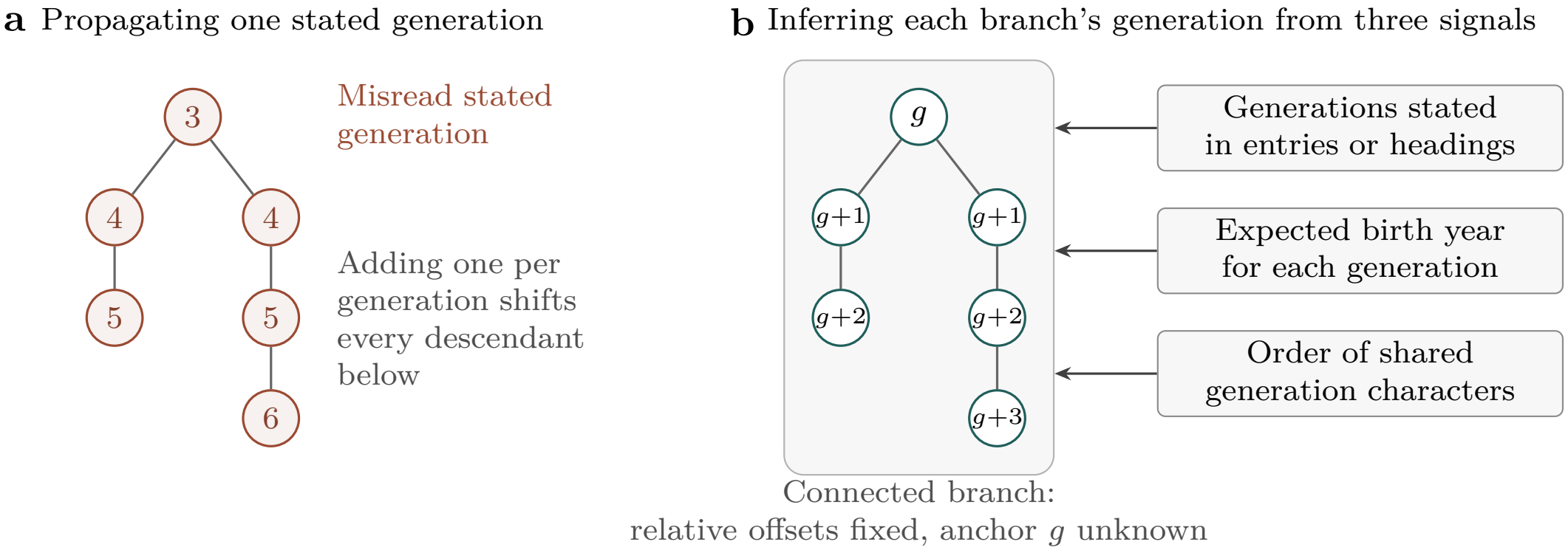
\begin{figure}[t]
\centering
\begin{tikzpicture}[figfont,
  man/.style={circle, draw=accent, fill=white, line width=.6pt, minimum size=.5cm,
    inner sep=0pt, font=\scriptsize},
  bad/.style={man, draw=accent2, fill=accent2!8, text=accent2!85!black},
  anch/.style={draw=black!45, fill=black!3, rounded corners=2pt, font=\scriptsize,
    align=center, inner sep=2.5pt, text width=3.45cm},
  edge/.style={draw=black!60, line width=.6pt},
  plus/.style={font=\tiny, text=black!55, inner sep=1pt}]
  \node[panellbl, anchor=west] at (-.4,2.35) {a};
  \node[lbl, anchor=west, text=black] at (-.1,2.35) {Propagating one stated generation};
  \node[bad] (a0) at (1.3,1.5) {3};
  \node[bad] (a1) at (0.6,.6) {4};
  \node[bad] (a2) at (2.0,.6) {4};
  \node[bad] (a3) at (0.6,-.3) {5};
  \node[bad] (a4) at (2.0,-.3) {5};
  \node[bad] (a5) at (2.0,-1.2) {6};
  \foreach \p/\c in {a0/a1,a0/a2,a1/a3,a2/a4,a4/a5} \draw[edge] (\p) -- (\c);
  \node[lbl, text=accent2, anchor=west, text width=2.5cm, align=left] at (2.55,1.5)
    {Misread stated\\generation};
  \node[lbl, anchor=west, text width=2.6cm, align=left] at (2.55,-.3)
    {Adding one per generation shifts every descendant below};
  \node[panellbl, anchor=west] at (6.1,2.35) {b};
  \node[lbl, anchor=west, text=black] at (6.4,2.35) {Inferring each branch's generation from three signals};
  \node[man] (b0) at (7.8,1.5) {$g$};
  \node[man] (b1) at (7.1,.6) {\tiny $g{+}1$};
  \node[man] (b2) at (8.5,.6) {\tiny $g{+}1$};
  \node[man] (b3) at (7.1,-.3) {\tiny $g{+}2$};
  \node[man] (b4) at (8.5,-.3) {\tiny $g{+}2$};
  \node[man] (b5) at (8.5,-1.2) {\tiny $g{+}3$};
  \foreach \p/\c in {b0/b1,b0/b2,b1/b3,b2/b4,b4/b5} \draw[edge] (\p) -- (\c);
  \begin{scope}[on background layer]
    \node[grp, fit=(b0)(b1)(b5)(b3)] (blk) {};
  \end{scope}
  \node[lbl, anchor=north] at (blk.south) {Connected branch:\\ relative offsets fixed, anchor $g$ unknown};
  \node[anch] (s) at (11.75,1.4) {Generations stated\\in entries or headings};
  \node[anch] (y) at (11.75,.3) {Expected birth year\\for each generation};
  \node[anch] (z) at (11.75,-.8) {Order of shared\\generation characters};
  \foreach \n in {s,y,z} \draw[flow] (\n.west) -- (\n.west -| blk.east);
\end{tikzpicture}
\caption{Assigning generations. (a) Propagating a single stated generation down the tree lets one misread value shift every descendant below it. (b) Biological links fix relative generation offsets within each connected branch; each branch's absolute anchor $g$ is then inferred jointly from three independent signals across the book.}
\label{fig:generations}
\end{figure}

Both repairs depend on knowing each person's generation counted from the lineage founder, which we infer across the book before and after each repair step (Figure~\ref{fig:stage3}). Few entries state this number explicitly, since many books print the generation only in a section heading or pedigree margin, and even stated numbers can be missed or misread. Simply propagating stated generation numbers down father--son links cannot detect an outlier: a single misread number shifts every descendant below it while leaving the branch internally consistent (Figure~\ref{fig:generations}a).

We therefore assign generations jointly across each book using multiple independent signals (Figure~\ref{fig:generations}b). Because each biological link fixes a difference of exactly one generation between father and child (whereas an adoption need not), biological links partition the tree into connected branches within which every man's generation offset from the branch head is fixed, even when the head's own generation is unknown. Anchoring each branch at an absolute generation rests on three independent signals: generations explicitly stated in its members' entries or headings; the book's birth-year progression across generations;\footnote{Estimated by a linear fit mapping average birth year to generation number across the book, since successive generations are typically born roughly 25--30 years apart \citep{fenner2005}.} and the lineage's order of generation characters.\footnote{Many Chinese lineages assign a shared character to all men of the same generation in their two-character personal names \citep[pp.~355--360]{wang2023genealogy}; the sequence of these characters across successive generations is recovered from linked father--son pairs.} Because these signals do not always agree or provide sufficient coverage, stated generations that contradict the birth-year progression are discarded as outliers, and any branch lacking sufficient evidence is left unassigned rather than given an arbitrary generation. Whenever tree repair alters the connected branches, generations are re-estimated across the book.

Stage~3 outputs one consolidated record per person, combining the biographical fields and standardized dates of Table~\ref{tab:schema} with stated and inferred generations, and pointers to the person's biological father, adoptive father, and children. For every link, the record also retains the father's name as cited in the text and the rule or model step that established the match, ensuring that every edge of the reconstructed family tree can be traced back to its source evidence.

\FloatBarrier

\section{Evaluation}
\label{sec:evaluation}

We applied the pipeline to 120 genealogies drawn at random from the collections of the Shanghai Library and FamilySearch.\footnote{The books are an equal-probability sample of the more than ten thousand premodern genealogies that the two collections hold once duplicate copies are removed. Appendix~\ref{app:corpus} describes the sample.} Of the 120 books, 85 are set mainly in vertical columns, 28 in horizontal bands, and 7 in pedigree charts. Of these 120, six hold no personal genealogical records in their scanned volumes. The 114 books that do contain such records together yield 256,546 men. 

In order to assess the reliability of the reconstructed family trees, we evaluate the output in three complementary ways: 1) by a field-by-field comparison against a manual transcription of one genealogy (Section~\ref{sec:handcoded}), 2) by automated consistency checks and structural diagnostics computed for every book without manual labels (Section~\ref{sec:labelfree}), and 3) by checking whether corpus-wide adult age at death---which tests Stages~1 and~2 across books, though not father--son linkage---agrees with published estimates compiled by hand from genealogies (Section~\ref{sec:history}).

\subsection{Validation Against a Manual Transcription}
\label{sec:handcoded}

To test the pipeline against human-curated data, we compare its output for the Ma lineage of Tongcheng (\emph{Tongcheng Fufeng Ma shi zupu}~\zh{桐城扶風馬氏族譜}; \citealt{telford1990,shiue2025}), a genealogy set in horizontal bands, with an independent manual transcription of the same book compiled by more than 10 researchers whom we hired from the Shanghai University of Finance and Economics (Table~\ref{tab:ma}). Following the structure of a family tree, the comparison evaluates three components that together determine the shape of the tree and the demographic quantities derived from it: the men recovered (1,515 in the transcription and 1,510 from the pipeline), the biological and adoptive father--son links that connect them, and each man's generation and years of birth and death. To compare links or attributes for a given man, he must first be paired across the two sources. We pair men by name and break ties among namesakes using their remaining attributes, always excluding the attribute under evaluation so that the comparison is never circular---pairing by name and father, for instance, would make every father match by construction (Appendix~\ref{app:pairing}).

\begin{table}[t]
\centering
\small
\caption{Comparison of the pipeline with the manual transcription for the Ma lineage. Each value is a share of the men, fathers, or adoptions in the column `Out of'. Values in parentheses admit variant spellings of a name, or a difference of one year in a date.}
\label{tab:ma}
\begin{tabular}{@{}p{0.66\textwidth}rr@{}}
\toprule
Comparison & Out of & Share \\
\midrule
\multicolumn{3}{@{}l}{\emph{Men}} \\
\quad In manual transcription, recovered by pipeline & 1,515 & 0.91 (0.95) \\
\quad In pipeline output, matched to manual transcription & 1,510 & 0.92 (0.95) \\
\multicolumn{3}{@{}l}{\emph{Biological father of each man}} \\
\quad Same biological father in both & 1,302 & 0.939 \\
\quad Listed as adoptive father by pipeline & & 0.034 \\
\quad Different father assigned & & 0.015 \\
\quad No father assigned by pipeline & & 0.012 \\
\multicolumn{3}{@{}l}{\emph{Adoptions}} \\
\quad In manual transcription, recovered by pipeline & 92 & 0.88 \\
\quad In pipeline output, matched to manual transcription & 156 & 0.52 \\
\multicolumn{3}{@{}l}{\emph{Attributes of paired men}} \\
\quad Generation & 1,424 & 0.92 \\
\quad Year of birth & 1,268 & 0.95 (0.97) \\
\quad Year of death & 758 & 0.96 (0.98) \\
\bottomrule
\end{tabular}
\end{table}

The pipeline recovers 91\,\% of the transcribed men under their exact name and 95\,\% when variant characters are admitted, with 92\,\% (95\,\%) of pipeline men likewise appearing in the manual transcription. Among the 1,302 men whose biological fathers can be compared, 93.9\,\% are linked to the same father in the manual transcription and in the pipeline output,  and another 3.4\,\% reflect a difference in recording convention rather than a linking error: when an entry calls a man the adopted heir (\zh{嗣子}) of a relative, the manual transcription enters the adoptive father in the father field, whereas the pipeline records the adoptive father and biological father in separate fields. This same convention explains why the pipeline records more adoptions (156) than the transcription explicitly flags (92), while recovering 88\,\% of the adoptions the transcription does flag. Only 1.5\,\% of links point to a different man---most often a namesake or a name differing by one character---and in 1.2\,\% of cases, the pipeline identifies no father.

For men paired across both sources, birth and death years agree in 95\,\% and 96\,\% of cases (97\,\% and 98\,\% within one year), and generation numbers agree in 92\,\%. Most of the 115 generation mismatches do not reflect separate mistakes: 80 of them come from just 21 branches where a single man was placed in the wrong generation, automatically shifting every descendant below him by the same amount. Hand-checking those 21 branches shows errors on both sides---either the pipeline attached a branch head to the wrong father, or a human coder mis-entered a son's generation---confirming that a disagreement with the manual transcription does not always indicate a pipeline error.

\subsection{Automated Quality Checking}
\label{sec:labelfree}

Validation against a manual transcription establishes accuracy on one lineage, but human checking cannot be repeated across a large historical corpus whose volumes vary widely in print condition, archival completeness, and layout complexity. To extend quality assurance to every book without manual labels, we run an automated screen that flags evident defects and summarizes the reliability of each reconstructed tree. The screen combines two kinds of evidence: end-to-end consistency checks against explicit statements in the book (Table~\ref{tab:quality}) and book-level structural diagnostics (Appendix~\ref{app:quality}).

The consistency checks test parentage and chronology directly against the text. First, a lightweight rule-based parser reads stated parentage from verbatim entry headings and asks whether the final tree links each man to a father of that name. Because this check compares the finished tree directly with the raw heading text, it catches cross-stage errors in reading order, record segmentation, or linking; in the median book, 89\,\% of stated parentage headings are realized as a link, and only 3.8\,\% of realized links disagree with the stated father's name. Second, we check father--son birth intervals against biological plausibility to surface date-parsing errors or mislinked branches: in the median book, no links reverse birth order, only 1.8\,\% fall outside 15--60 years, and the median father--son age gap is 25.9 years.

Complementing these link-level checks, book-level structural diagnostics track how much of each volume is captured in person or essay records and how tightly the resulting tree is connected (Table~\ref{tab:diagnostics}). Together, the consistency checks and diagnostics summarize each book into a usability grade---\emph{good}, \emph{medium}, or \emph{bad}---that accompanies the reconstructed data. Because wrong links compound across generations, these grades help researchers identify volumes that warrant closer inspection, focus genealogical analyses on cleaner trees, and check whether empirical findings remain robust across quality tiers.

\begin{table}[t]
\centering
\small
\caption{Checks computed for every book without manual labels, with their median and interquartile range (IQR) across the 114 books that contain genealogical records.}
\label{tab:quality}
\begin{tabular}{@{}>{\raggedright\arraybackslash}p{0.19\textwidth}p{0.53\textwidth}rr@{}}
\toprule
Compared with & Metric & Median & IQR \\
\midrule
Stated parentage & Statements per man & 0.31 & 0.08--0.67 \\
 & Statements realized as a link & 0.89 & 0.70--0.96 \\
 & Realized links naming a different man & 0.038 & 0.011--0.138 \\
Birth years & Links with the son born no later than his father & 0.000 & 0.000--0.006 \\
 & Links with the births under 15 or over 60 years apart, or reversed & 0.018 & 0.007--0.037 \\
 & Median years between the births of father and son & 25.9 & 19.9--30.0 \\
\bottomrule
\end{tabular}
\end{table}

\subsection{Consistency with Historical Evidence}
\label{sec:history}

Finally, we compare adult age at death across our corpus with estimates compiled by hand by historical demographers. Because this statistic relies on each man's birth and death years rather than on father--son links, it tests Stages~1 and~2 of the pipeline---recovering ordered text from the page, dividing it into person records, and parsing dates---across the corpus, complementing the single-book validation of Section~\ref{sec:handcoded} and the automated quality checks of Section~\ref{sec:labelfree}. As benchmarks, we use \citet{liu1992,liu1995} and \citet{zhao1997}, who recomputed cohort life tables from Liu's 49 lineages, asking whether our automated output reproduces both the level and long-run trajectory of adult survival and the compilation patterns characteristic of genealogical records \citep[ch.~5]{liu1992}.

\begin{figure}[t]
\centering
\includegraphics[width=\textwidth]{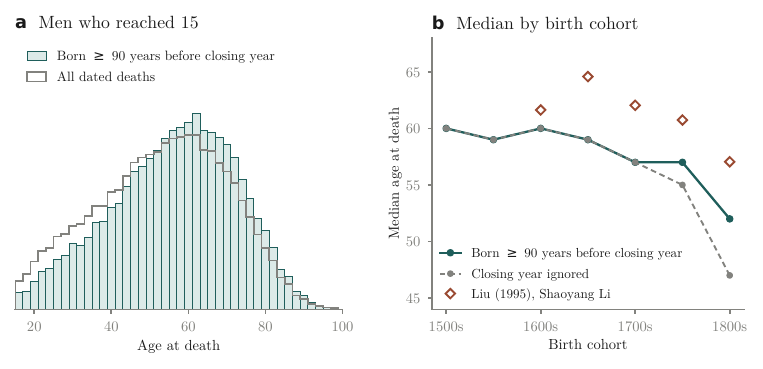}
\caption{Age at death of adult men in our sample. (a) All dated adult deaths (outline), and those of men born at least 90 years before their book's estimated closing year (filled). (b) Median age at death by fifty-year birth cohort, before and after that restriction, against the medians of \citet{liu1995} for the Shaoyang Li lineage.}
\label{fig:ageatdeath}
\end{figure}

In our sample, 57,578 men have a recorded age at death. Only 1.9\,\% of them died before age 15, reflecting compilation practice rather than child mortality: sons who died young rarely received dated entries, which is why genealogical mortality studies begin in adulthood \citep{harrell1987,telford1990,liu1992,campbelllee2002}. Among adult men (Figure~\ref{fig:ageatdeath}a), the unrestricted distribution (in outline) is visibly pulled toward younger ages because a genealogy stops recording when it is compiled, so men born a few decades earlier can appear with a death year only if they died young. Restricting the sample to men born at least 90 years before their book's estimated closing year reduces right-censoring.\footnote{Because verified compilation dates are unavailable for every volume, we approximate each book's closing year as the larger of the 99th percentiles of its recorded birth and death years among books with at least 50 recorded birth years. Under the 90-year restriction, 76 books contribute 39,158 dated adult deaths born between 1500 and 1899.} The distribution shifts rightward to a smooth curve peaking in the early sixties (filled), and the overall adult median rises from 54 to 57 years, which is within the fifties-to-early-sixties range documented for Ming--Qing lineages \citep{liu1992,liu1995}.

Figure~\ref{fig:ageatdeath}b tracks the median adult age at death across fifty-year birth cohorts. Without the 90-year restriction, right-censoring pulls the early-1800s median down to 47; applying it lifts that cohort to 52, yet a clear downward trend remains, from 60 in 1600--1649 to 57 in the 1700s and 52 in 1800--1849. Resampling whole books confirms that the decline is already present by 1700--1749 ($-3$ years, 95\,\% interval $-5$ to $-2$), and, importantly, the drop from 1600--1649 to 1800--1849 holds within each of the three book-quality grades of Section~\ref{sec:labelfree}. This mirrors the cohort profile \citet{liu1995} finds for the Shaoyang Li lineage of Hunan, where the median peaks in the late seventeenth century and declines steadily across the eighteenth and early nineteenth centuries (from 64.6 in 1648--1697 to 57.1 in 1798--1822). Our medians lie 1.6 to 5.6 years below hers, consistent with her observation that the Shaoyang Li were unusually long-lived among the lineages she studied.

\begin{table}[t]
\centering
\small
\caption{Expectation of life of men at ages 30 to 60, from men born at least 90 years before their book's estimated closing year, beside the 49 lineages that \citet{zhao1997} computes from the data of \citet{liu1992}. The last row compares our 1750--1799 cohort with their 1750--1759.}
\label{tab:lifeexp}
\begin{tabular}{@{}lcccc@{}}
\toprule
 & \multicolumn{4}{c}{Expectation of life at age (ours / 49 lineages)} \\
\cmidrule(l){2-5}
Birth cohort & 30 & 40 & 50 & 60 \\
\midrule
1500--1549 & 30.4 / 31.8 & 22.4 / 23.9 & 16.0 / 17.3 & 10.5 / 11.9 \\
1550--1599 & 29.8 / 29.6 & 22.0 / 22.1 & 15.3 / 16.1 & 10.4 / 10.8 \\
1600--1649 & 30.5 / 29.4 & 22.6 / 22.7 & 16.1 / 16.9 & 10.7 / 11.7 \\
1650--1699 & 29.2 / 29.5 & 21.5 / 22.4 & 15.1 / 16.3 & 10.3 / 11.3 \\
1700--1749 & 28.4 / 28.8 & 21.2 / 21.8 & 15.4 / 16.0 & 10.6 / 11.1 \\
1750--1799 & 28.0 / 27.2 & 20.9 / 20.5 & 14.7 / 14.6 & 10.0 / \phantom{0}9.9 \\
\bottomrule
\end{tabular}
\end{table}

Whereas Figure~\ref{fig:ageatdeath}b compares cohort medians against a single long-lived lineage, Table~\ref{tab:lifeexp} benchmarks adult life expectancy across multiple lineages against the life tables \citet{zhao1997} computes for 49 lineages from \citet{liu1992}. Across the 1500--1749 cohorts, every cell at ages 30, 40, 50, and 60 lies within 1.6 years of Zhao's, and our 1750--1799 cohort closely tracks his final 1750--1759 row as well. Because our series applies the 90-year exposure window, the eighteenth-century decline cannot be attributed solely to right-censoring, consistent with \citet{liu1992,liu1995}. The one feature of Zhao's table that is muted in our corpus is the elevated life expectancy of the 1500--1549 cohort: at age 30, Zhao's series peaks at 31.8 years in 1500--1549, whereas ours stands at 30.4, comparable to 30.5 in 1600--1649. 

These agreements do not imply that the estimated life expectancies reflect the true mortality of the underlying population, because the studies we compare against share the same sample restriction: they compute mortality only from men with both birth and death dates recorded. \citet{telford1990}, who imputes missing dates in six Tongcheng genealogies from the dates of relatives, shows that men recorded with complete dates were of higher status and lived longer than the rest of their lineage, causing complete-case estimates to understate mortality.
What the close agreement in Figure~\ref{fig:ageatdeath} and Table~\ref{tab:lifeexp} establishes, therefore, is that the pipeline recovers the same demographic levels, trends, and recording patterns that historians have compiled by hand from genealogical records.

\FloatBarrier

\section{Concluding Discussion}
\label{sec:discussion}

The pipeline presented in this paper addresses the problem of turning Chinese genealogies into structured, intergenerationally linked data. We divide this task into three parts, each addressed by a separate stage of the pipeline, as outlined in Section~\ref{sec:problems}.  In Section~\ref{sec:evaluation}, we show the resulting trees agree closely with what the books themselves state and with what historians have found by manual transcription. Moreover, each record preserves the verbatim text of its entry and the pages it came from, and every link retains the evidence on which it rests, so that an error can be traced to the stage that produced it and any relation can be checked against the page. Furthermore, since each stage is defined by the output rather than by the particular model used, improved recognition engines or language models can be substituted as they become available. The automated checks in  Section~\ref{sec:labelfree} also allow us to assess whether these substitutions improve upon the consistency of the reconstructed trees, without a new manual transcription.

The pipeline also has limitations. First, errors made at one stage may carry over to later stages. For example, a character misread by the recognition engine stays in the record unless the correction step of Stage~2 catches it.  Language models can also produce text that is not in their input, a failure known as hallucination \citep{huang2025hallucination,bai2024mllmhallucination}, and they follow the constraints of a prompt less reliably as the constraints multiply \citep{jiang2024followbench,jaroslawicz2025ifscale}. Although the automated checks identify inconsistencies, they cannot detect every error. Second, the pipeline can recover only what the original genealogies record. These sources often omit infant deaths, for example, provide more complete demographic information for men who lived longer, and under-record wives and daughters \citep{harrell1987,telford1990}. The pipeline does not correct these omissions, and researchers must account for them when using the reconstructed data. 

Read with these limits in mind, the pipeline offers many directions of future research, from understanding the contents and characteristics of the corpus, to analyzing the meaning of kinship culture in China. To give one example, \citet[p.~321]{wang2023genealogy} identifies a handful of families whose genealogies claim descent from prestigious figures in history. By extending the limited number of genealogies that can be examined manually, the pipeline could help researchers assess how widespread these practices were. The essays kept in every genealogy, among them household rules, accounts of migration and histories of the book's compilation, can moreover be analyzed at scale with the text-mining methods designed for Chinese historical sources \citep{keller2026mining}. The creation of linked records will also extend the multigenerational analyses of mobility, marriage, fertility and status discussed above to a broader range of lineages and local conditions. Current studies draw on six or seven lineages from one county or region \citep{shiue2017,shiue2025,hu2023}, whereas the same questions can now be asked of lineages in several provinces and under different local conditions. Because the trees span many generations, the influence of grandfathers, uncles and the wider lineage can be measured alongside that of the father, and the surnames and origins of wives record the marriage networks between lineages. Record-linkage methods developed for Chinese historical databases \citep{yu2026} would extend these analyses further, by linking men across the editions of a lineage, to household registers \citep{campbelllee2002}, to civil examination rosters \citep{campbell2026kin}, and to databases of officials and elites such as the China Biographical Database (CBDB) \citep{chen_wang_2022_cbdb} and the China Government Employee Database--Qing (CGED-Q) \citep{chen2020big}.

More broadly, the same challenges arise across many other historical sources---Chinese and non-Chinese alike---such as land and loan contracts, probate inventories, and merchant ledgers. As multimodal models increasingly handle basic transcription \citep{greif2025mllm}, the harder task is recovering records whose fields are carried by page layout and linking the people and objects they mention into a relational database. In historical land and loan contracts, for instance, parties, witnesses, and marks occupy layout-defined positions whose conventions vary across periods and lineages \citep{chen2025forestland} yet remain stable within a collection, while the same plots, prices, and individuals recur across a household's or village's contracts, so that their relations must be reconstructed across documents much as fathers and sons are reconstructed here.

Looking across genealogies and similar archives, our approach points to three generalizable lessons for turning complex historical documents into research data. First, when layout encodes structure, visual processing should pass to the language model neither a raw page image nor a plain string of text, but an annotated transcription that makes layout roles and visual relations explicit; this keeps reading rules transparent and adaptable while letting the language model focus on interpreting prose in context. Second, the unit of inference should be the volume or collection rather than the individual page: conventions that are ambiguous on one page become clear across an entire volume, and processing pages jointly---carrying context across page breaks and checking links across the whole book---catches local errors before they spread. Third, when a source records the same facts in more than one place, those internal cross-checks can support quality assurance where manual validation cannot scale \citep{johansen2026}. Retaining verbatim text and page provenance in every record allows automated consistency checks to flag defects and grade each volume, giving researchers a transparent basis for sample selection and robustness checks in downstream empirical analysis. Together, these principles offer a general framework for converting scanned historical archives---long accessible only through small, hand-coded samples---into linked, verifiable datasets at scale.

\FloatBarrier

\begin{appendices}
\counterwithin{table}{section}
\counterwithin{figure}{section}
\renewcommand{\thetable}{\thesection\arabic{table}}
\renewcommand{\thefigure}{\thesection\arabic{figure}}

\section{Implementation Details of the Pipeline}
\label{app:params}
\label{app:pipeline}

This appendix reports the vision model specifications, book-level adaptation statistics, and core decision rules for the three stages of Section~\ref{sec:pipeline}.

\subsection{Stage 1: Layout Models and Book-Level Adaptation}
\label{app:stage1}
\label{app:classify}
\label{app:booklevel}
\label{app:horizontal}
\label{app:readers}

\begin{figure}[ht]
\centering
\begin{subfigure}[t]{0.315\textwidth}
\centering
\includegraphics[width=\linewidth]{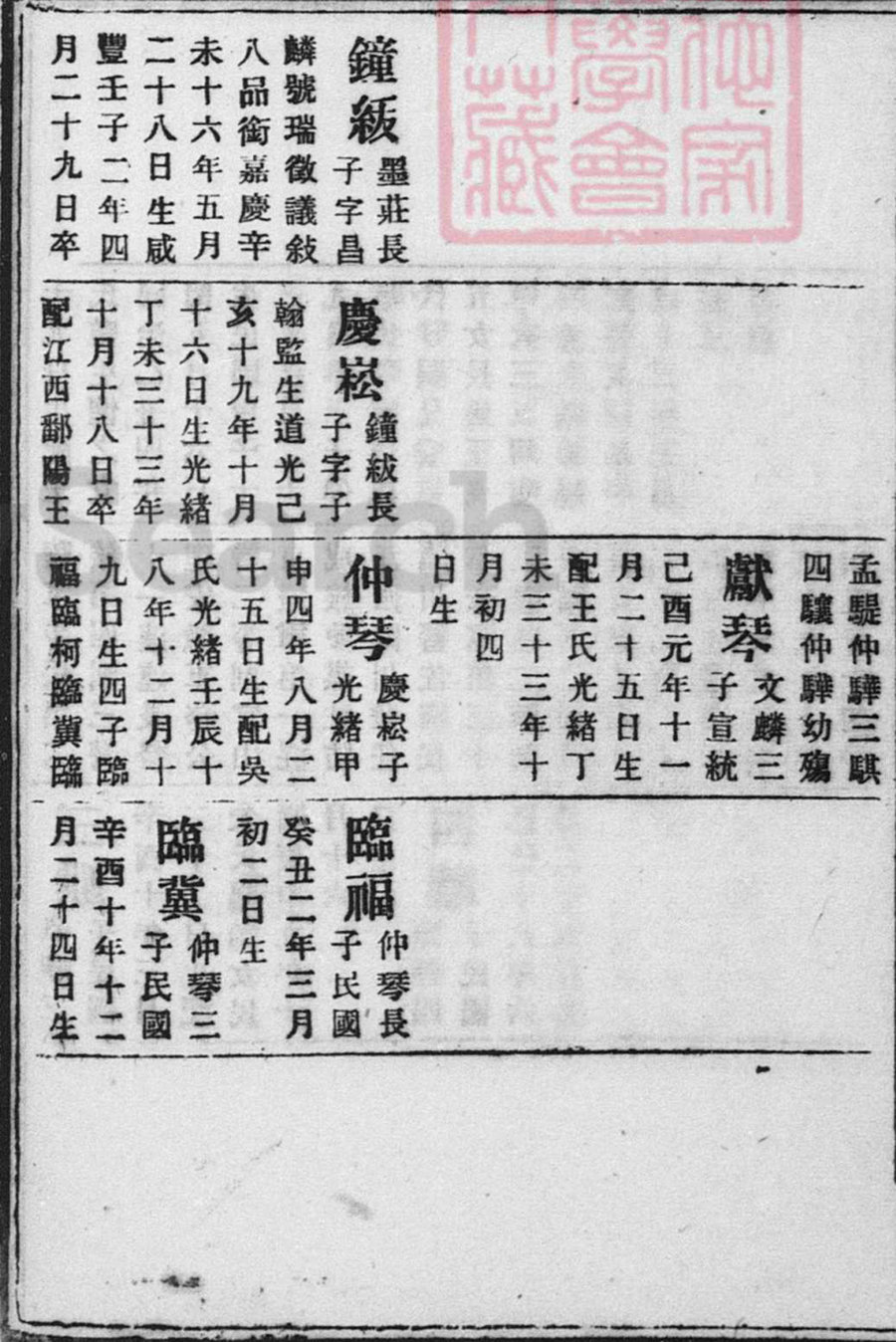}
\caption{As scanned}
\end{subfigure}\hfill
\begin{subfigure}[t]{0.315\textwidth}
\centering
\includegraphics[width=\linewidth]{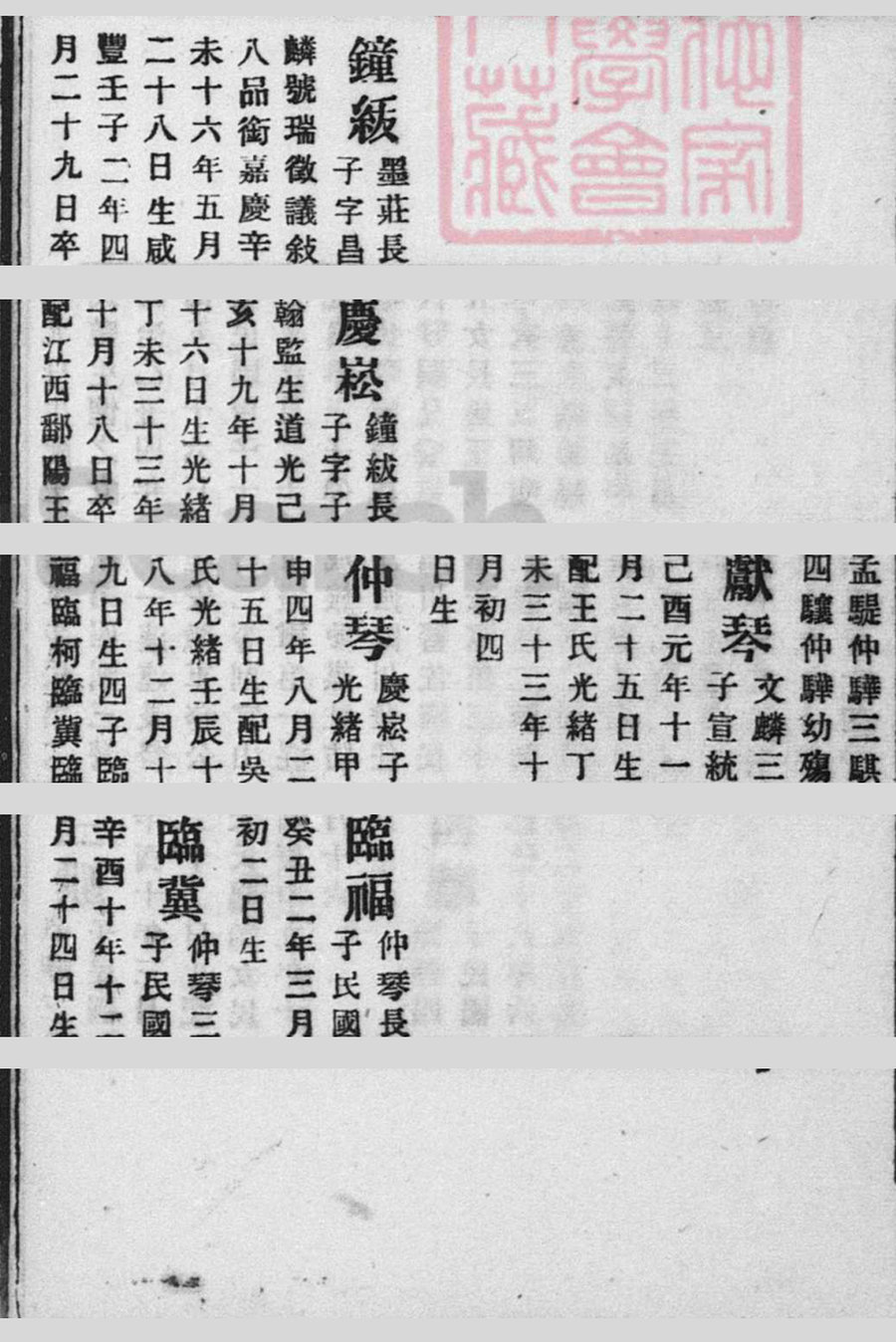}
\caption{Borders erased}
\end{subfigure}\hfill
\begin{subfigure}[t]{0.315\textwidth}
\centering
\includegraphics[width=\linewidth]{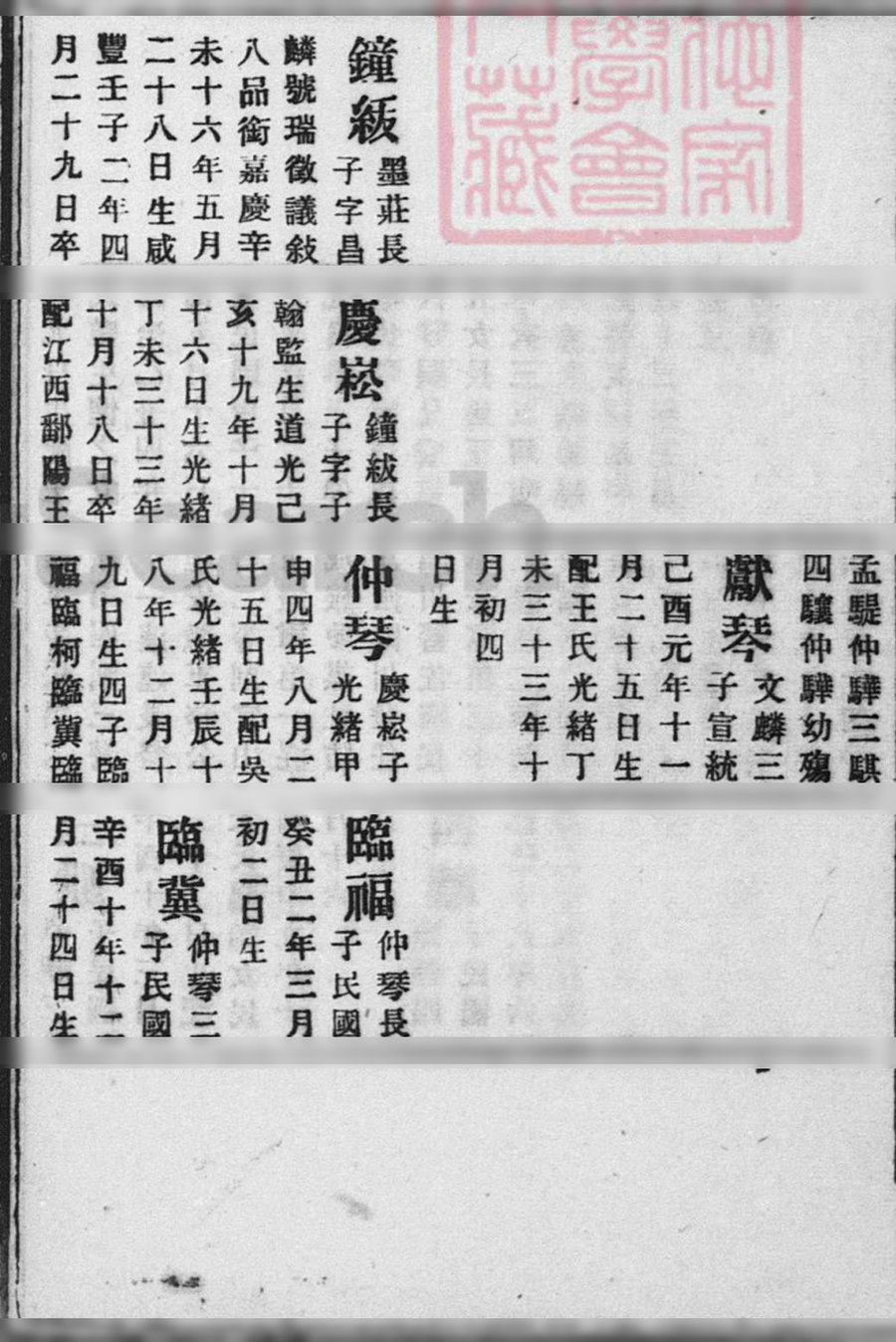}
\caption{Borders blurred}
\end{subfigure}
\caption{Augmenting the band-detection training set. Every labeled page enters the training set both as scanned (a) and with its band borders erased (b) or blurred (c), so that the detector cannot rely on the printed line.}
\label{fig:augment}
\end{figure}

Stage~1 relies on two trained vision models: a fine-tuned vision--language model that locates the printed page within each scan and assigns its provisional layout class (Section~\ref{sec:classify}), and an object detector that locates the horizontal bands on horizontal pages (Section~\ref{sec:horizontal}). Table~\ref{tab:stage1models} summarizes the architecture, training data, and held-out accuracy of both models, and Figure~\ref{fig:augment} illustrates the border-erasure and blurring augmentations used to train the band detector so that it does not rely on intact printed lines.

\begin{table}[ht]
\centering
\small
\caption{The vision models of Stage~1.}
\label{tab:layoutmodel}
\label{tab:bandmodel}
\label{tab:stage1models}
\begin{tabular}{@{}>{\raggedright\arraybackslash}p{0.18\textwidth}>{\raggedright\arraybackslash}p{0.37\textwidth}>{\raggedright\arraybackslash}p{0.37\textwidth}@{}}
\toprule
 & Layout and page-box model (Section~\ref{sec:classify}) & Horizontal band detector (Section~\ref{sec:horizontal}) \\
\midrule
Model & Qwen3.5-4B fine-tuned with LoRA & YOLOv8 object detector \\ \addlinespace
Training data & 2,267 labeled pages from about 100 books for layout classes and 811 pages for page boxes & 1,316 labeled pages, augmented with border erasure and blurring (Figure~\ref{fig:augment}); 167 validation and 162 test pages held out \\ \addlinespace
Accuracy & On 3,640 pages across 6 hand-labeled books: 90.5\,\% from the model alone, rising to 98.1\,\% after context revision & On the 162 test pages: precision 1.000, recall 0.986, mAP@50 0.994 \\
\bottomrule
\end{tabular}
\end{table}

To adapt the readers to the compilation and scanning conventions of each genealogy, several parameters are estimated once at the book level before individual pages are ordered (Section~\ref{sec:booklevel}). Table~\ref{tab:booklevel} reports these book-level statistics and their distributions across the corpus. For the two binary conventions---whether a scan holds one printed page or two facing pages, and whether a man's name is placed at the right-hand edge of his entry or centered---the book-level statistic separates the corpus into two disjoint modes with a wide empty gap between them, so any threshold inside the gap produces the exact same classification.

\begin{table}[ht]
\centering
\small
\caption{Parameters fixed once per book. For the two binary conventions, the threshold lies in the empty gap between the two modes observed in the corpus.}
\label{tab:booklevel}
\begin{tabular}{@{}>{\raggedright\arraybackslash}p{0.22\textwidth}>{\raggedright\arraybackslash}p{0.28\textwidth}>{\raggedright\arraybackslash}p{0.22\textwidth}>{\raggedright\arraybackslash}p{0.20\textwidth}@{}}
\toprule
Decision & Statistic over the book & Values in the corpus & Rule \\
\midrule
One or two printed pages per scan & Share of scans on which the page detector returns more than one box & 0.60--0.98 in books printed as facing pages; 0.01--0.08 in all others & Two pages per scan if share $\geq 0.50$ \\ \addlinespace
Name at the edge of its entry or centered & Share of named entries on vertical pages with a column of entry text to the right of the name & 0.94 in the book that centers its names; $\leq 0.28$ in all others & Centered if share $\geq 0.60$ \\ \addlinespace
Typical band height ($h$) & Lower quartile of the heights of all bands detected in the book & --- & Rescaled to each page in proportion to page height \\
\bottomrule
\end{tabular}
\end{table}

Using these book-level quantities alongside OCR and band-detection outputs, Stage~1 revises isolated low-confidence page classifications against neighboring pages and downstream band signals, since compilers do not alternate page designs from page to page. On horizontal pages, the book's typical band height $h$ provides the reference scale for reconciling overlapping or split band detections; where horizontal bands are combined with pedigree lines (Figure~\ref{fig:horizontal}c), positional father--son links are retained only when they are consistent with the fathers, sons, and generation characters stated in the entry text. On pedigree pages, character boxes are masked out of the binarized image and connecting lines are thinned to one-pixel skeletons \citep{zhangsuen1984} before tracing father--son paths downward from each name node.

\FloatBarrier

\subsection{Stages 2 and 3: Verification and Linkage Rules}
\label{app:stage2}
\label{app:stage3}

Both Stage~2 and Stage~3 use Gemini~3.8 Flash; the instructions and guardrails for each LLM step are summarized in Appendix~\ref{app:prompts}.

\noindent\textbf{Stage~2 verification} (Section~\ref{sec:stage2}). To prevent the LLM from confusing the three numbers that may appear in an entry heading---a man's generation (\emph{shi}~\zh{世}), his birth order among brothers, and a generation-character ordinal identifier (\emph{hangdi}~\zh{行第})---the extraction prompt enforces mutual exclusion so that any single number populates at most one field. Before a record is retained or carried forward as context, deterministic code checks its extracted attributes against the verbatim entry text: generation numbers and adoption events are kept only when their supporting phrase appears verbatim in the entry, and on pedigree pages any text absent from the page is stripped.

\medskip
\noindent\textbf{Stage~3 linkage and tree repair} (Section~\ref{sec:stage3}). In rule-based record linkage (Section~\ref{sec:merge}), same-name records are prevented from merging when their stated generations, birth years, or cited fathers and courtesy names conflict; when a pedigree node is merged with a biographical entry, the father stated in prose takes precedence over a drawn line, while lists of sons from both sources are combined. Candidate fathers are ranked by the tiered weights and demographic vetoes in Table~\ref{tab:score}. Non-exact father matches via character visual similarity \citep{yu2026} are accepted only when they clear a strict similarity margin over rival candidates or are confirmed by the candidate's list of sons, and must satisfy all chronological vetoes. During global tree repair (Section~\ref{sec:repair}), father--child links that create structural cycles or severe chronological inversions across descendants are severed before generation numbers are assigned jointly across the book.

\begin{table}[ht]
\centering
\small
\caption{The evidence used to score a candidate father (Section~\ref{sec:merge}). Weights rank rival candidates, and a veto removes a candidate regardless of its other evidence.}
\label{tab:score}
\begin{tabular}{@{}p{0.66\textwidth}r@{}}
\toprule
Evidence & Weight \\
\midrule
The candidate's list of sons names the child & $+200$ \\
Generations differ by exactly one & $+100$ \\
Birth years 13 to 70 years apart & $+40$ \\
Another son of the candidate is mentioned in the child's entry & $+30$ \\
A courtesy name of the candidate is mentioned in the child's entry & $+20$ \\
Only one of the two has a stated generation & $+10$ \\
Birth years 12 or fewer, or more than 70, years apart & $-250$ \\
The child not 0--2 generations below, nor in the list of sons & Veto \\
The two share a generation character & Veto \\
The father born 20 or more years after the child, or more than 160 years before & Veto \\
The child born more than 40 years after the father's death & Veto \\
\bottomrule
\end{tabular}
\end{table}

\clearpage

\section{Summary of LLM Prompts}
\label{app:prompts}

The prompts of Stages~2 and~3 are written in Chinese. Table~\ref{tab:prompts} summarizes each LLM step in the order of the pipeline, specifying its inputs, core task, and the guardrails that govern its decisions.

\begin{table}[ht]
\centering
\small
\caption{Summary of the LLM prompts used in Stages~2 and~3, in the order of the pipeline.}
\label{tab:prompts}
\begin{tabular}{@{}>{\raggedright\arraybackslash}p{0.20\textwidth}>{\raggedright\arraybackslash}p{0.22\textwidth}>{\raggedright\arraybackslash}p{0.50\textwidth}@{}}
\toprule
Step & Inputs & Core instructions and guardrails \\
\midrule
Page post-correction (Section~\ref{sec:correct}) & Page image and Stage~1 annotated transcription & Resolve uncertain OCR characters and repair interleaved columns in right-to-left reading order, keeping small-type boundary markers aligned with each man's name. Strictly prohibited from adding text absent from the OCR stream or continuing beyond the page. \\ \addlinespace
Record segmentation and continuation (Section~\ref{sec:record}) & Corrected page text and trailing context from preceding page & First test whether the page opens by continuing an unfinished record from the preceding page, using grammatical truncation and structural completeness (names $\to$ dates $\to$ offices $\to$ spouses $\to$ sons). Forbid continuation when the page opens with a new title or person heading, or when the preceding record ends with a closing formula or signature. Extract remaining entries as new person or essay records with verbatim text. \\ \addlinespace
Disambiguating entry numbers (Section~\ref{sec:record}) & Individual entry text (within Stage~2 extraction) & Keep generation (\emph{shi}~\zh{世}), lineage-wide ordinal identifier (\emph{hangdi}~\zh{行第}), and birth order among brothers strictly separate via mutual exclusion: a single number may populate at most one field. Record a value only when explicitly stated in the entry; never infer or carry over a generation from neighboring records. \\ \addlinespace
Namesake clustering (Section~\ref{sec:merge}) & Unresolved group of three or more same-name records close in generation & Partition records into distinct individuals based on corroborating biographical evidence (shared courtesy names, adoption statements) versus conflicting evidence (distinct courtesy names, vital dates, or spouses), distinguishing biological from adoptive fathers. \\ \addlinespace
Re-attaching unlinked men (Section~\ref{sec:repair}) & Isolated record without a father and shortlisted candidate fathers & Decide whether to attach the record to a biological or adoptive candidate father, keep it independent when no candidate is supported, or discard it as a duplicate or non-member mention, accounting for women's entries and minor copying variants. \\
\bottomrule
\end{tabular}
\end{table}

\FloatBarrier

\section{Corpus Construction and Evaluation Details}
\label{app:evaluation}

This appendix provides details on the 120-book sample and the example pages shown in the figures, the book-level diagnostics and quality grades of Section~\ref{sec:labelfree}, and the record-pairing procedure used in the validation against the manual transcription in Section~\ref{sec:handcoded}.

\subsection{Composition of the Corpus and Example Sources}
\label{app:corpus}
\label{app:sources}

Table~\ref{tab:corpus} describes the 120 books in our sample. They were randomly drawn from the 11,447 premodern genealogies held by the Shanghai Library and FamilySearch once duplicate copies, editions of 1950 or later, and lineage documents other than genealogies (such as donor lists and deeds) are removed. Six of the books yield no men because their scanned volumes hold prefaces, ancestral hall regulations, tables, or household registers rather than a genealogical register of the lineage. The 120 books span 58 surnames, none of which supplies more than eight books. Table~\ref{tab:sources} lists the specific genealogies and page numbers from which the illustrative pages in the figures are taken.

\begin{table}[ht]
\centering
\small
\caption{Composition of the 120 books. Provinces are based on Qing dynasty administrative divisions.}
\label{tab:corpus}
\begin{tabular}{@{}lrr@{}}
\toprule
 & Books & \% of the corpus \\
\midrule
\multicolumn{3}{@{}l}{\emph{Collection}} \\
\quad Shanghai Library & 83 & 69.2 \\
\quad FamilySearch & 37 & 30.8 \\
\multicolumn{3}{@{}l}{\emph{Province}} \\
\quad Zhejiang & 36 & 30.0 \\
\quad Hunan & 25 & 20.8 \\
\quad Jiangsu & 18 & 15.0 \\
\quad Jiangxi & 13 & 10.8 \\
\quad Fujian (including Taiwan) & 8 & 6.7 \\
\quad Anhui & 5 & 4.2 \\
\quad Other or unknown & 15 & 12.5 \\
\multicolumn{3}{@{}l}{\emph{Surname}} \\
\quad Zhang \zh{張} & 8 & 6.7 \\
\quad Liu \zh{劉} & 7 & 5.8 \\
\quad Wu \zh{吳} & 6 & 5.0 \\
\quad Xu \zh{徐} & 5 & 4.2 \\
\quad Zhou \zh{周} & 5 & 4.2 \\
\quad Huang \zh{黃} & 4 & 3.3 \\
\quad Wang \zh{王} & 4 & 3.3 \\
\quad Zhu \zh{朱} & 4 & 3.3 \\
\quad Fan \zh{范} & 3 & 2.5 \\
\quad Hu \zh{胡} & 3 & 2.5 \\
\quad Lin \zh{林} & 3 & 2.5 \\
\quad Luo \zh{羅} & 3 & 2.5 \\
\quad Other or unknown & 65 & 54.2 \\
\bottomrule
\end{tabular}
\end{table}

\begin{table}[ht]
\centering
\small
\caption{Sources of the pages shown in the figures.}
\label{tab:sources}
\begin{tabular}{@{}>{\raggedright\arraybackslash}p{0.36\textwidth}>{\raggedright\arraybackslash}p{0.27\textwidth}>{\raggedright\arraybackslash}p{0.29\textwidth}@{}}
\toprule
Book & Source & Pages (figures) \\
\midrule
\emph{Yin shi zongpu}\newline \zh{殷氏宗譜}, 1876 & --- & 1 (\ref{fig:preprocess}); 10 (\ref{fig:designs}, \ref{fig:preprocess}, \ref{fig:vertical}) \\
\emph{Tongcheng Fufeng Ma shi zupu}\newline \zh{桐城扶風馬氏族譜} & --- & 262 (\ref{fig:designs}, \ref{fig:preprocess}, \ref{fig:horizontal}a, \ref{fig:augment}) \\
\emph{Chongxiu Yan shi qian Yue jiapu}\newline \zh{重修顏氏遷粵家譜} & --- & 211 (\ref{fig:designs}, \ref{fig:pedigree}) \\
\emph{Nanyang Ye shi zongpu}\newline \zh{南陽葉氏宗譜}, 48 \term{juan}{卷} and 1 (Tongcheng) & Shanghai Library, no.~877 & 223 (\ref{fig:horizontal}b) \\
\emph{Quantang Xiao shi sixiu zupu}\newline \zh{泉塘蕭氏四修族譜} (Ningxiang) & Shanghai Library, no.~3721 & 50 (\ref{fig:vertical}c) \\
\emph{Chenliujun Xie shi zongpu}\newline \zh{陳留郡謝氏宗譜} (Pingyang) & Shanghai Library, no.~4083 & 438 (\ref{fig:horizontal}c) \\
\emph{Cheng shi zupu}\newline \zh{程氏族譜}, 20 \emph{juan} and 1 (Guangdong) & FamilySearch & 190--191 (\ref{fig:pedigree}d) \\
\bottomrule
\end{tabular}
\end{table}

\FloatBarrier

\subsection{Further Diagnostics and Grades}
\label{app:quality}

The checks of Table~\ref{tab:quality} compare each reconstructed tree directly against explicit parentage and birth-year statements in the book to surface cross-stage inconsistencies. The diagnostics of Table~\ref{tab:diagnostics} describe how much of each book was read and how well its tree is connected. Because they cannot separate errors of the pipeline from properties of the source book itself---low connectedness, for example, may reflect an incomplete scan or unlinked branches in the original compilation---they are combined with the consistency checks to flag defects and assign each book a summary usability grade.

\begin{table}[ht]
\centering
\small
\caption{Checks and diagnostics published with every book, their median and interquartile range across the 114 books that yield men, and the thresholds of the grade. A book is graded good when it meets every condition in the column `Good if', bad when it meets any condition in the column `Bad if', and medium otherwise.}
\label{tab:diagnostics}
\begin{tabular}{@{}p{0.54\textwidth}rrcc@{}}
\toprule
 & Median & IQR & Good if & Bad if \\
\midrule
\multicolumn{5}{@{}l}{\emph{Checks (Table~\ref{tab:quality})}} \\
\quad Stated parentage realized as a link & 0.89 & 0.70--0.96 & $\geq 0.85$ & $< 0.50$ \\
\quad Realized links naming a different man & 0.038 & 0.011--0.138 & $\leq 0.05$ & $> 0.10$ \\
\quad Median years between father's and son's births & 25.9 & 19.9--30.0 & 22--36 & \\
\multicolumn{5}{@{}l}{\emph{Diagnostics}} \\
\quad Characters reaching a record or an essay & 0.90 & 0.75--0.97 & $\geq 0.70$ & \\
\quad Records with no parent, child, or generation & 0.010 & 0.000--0.036 & $\leq 0.15$ & \\
\quad Men sharing a name within their generation & 0.12 & 0.03--0.29 & $\leq 0.50$ & \\
\quad Men with a father in the tree & 0.79 & 0.62--0.88 & & \\
\quad Men in a connected group of ten or more & 0.63 & 0.35--0.81 & $\geq 0.60$ & $< 0.30$ \\
\bottomrule
\end{tabular}
\end{table}

In Table~\ref{tab:diagnostics}, the $\leq 0.05$ threshold for a good grade on realized links naming a different man reflects how errors compound across generations: even a 5\,\% error rate per link leaves a typical 14-generation line of descent unbroken only about half the time ($0.95^{14} \approx 0.49$). In books where fewer than 20\,\% of entries state parentage explicitly, the two parentage checks are skipped and the grade relies on the remaining diagnostics. Across the 114 books that yield men, 23 are graded good, 56 medium, and 35 bad.

\FloatBarrier

\subsection{Pairing Men for the Validation}
\label{app:pairing}

To compare links and attributes in Section~\ref{sec:handcoded}, men must first be paired across the manual transcription and the pipeline. Names on both sides are converted to simplified characters, and duplicate marriage rows in the manual transcription---which occasionally assigns a separate identifier to a second marriage of the same man---are merged when they agree on name, father, generation, and vital dates, reducing 1,553 identifiers to 1,515 distinct men. Pairing then proceeds sequentially: exact-name matches first (for 81\,\% of men, the name is unique on both sides), followed by one-character or courtesy-name variants (yielding the parenthetical figures in Table~\ref{tab:ma}), and finally remaining shared-character names with identical birth years and adjacent generations (omitted when evaluating birth years). Whenever multiple men share a name or a variant match is considered, pairing maximizes agreement on the remaining attributes while always excluding the attribute under evaluation so that the comparison is never circular. A father link is counted as agreeing only when the man assigned as father by the pipeline is paired with the man recorded as father in the manual transcription, evaluating fathers as individuals rather than strings.

\end{appendices}

\bibliographystyle{apalike}
\bibliography{references}

\end{document}